\documentclass[10pt,twocolumn,letterpaper]{article}

\usepackage[pagenumbers]{cvpr} 

\definecolor{cvprblue}{rgb}{0.21,0.49,0.74}
\usepackage[pagebackref,breaklinks,colorlinks,allcolors=cvprblue]{hyperref}

\usepackage{graphicx}
\usepackage{subcaption}

\usepackage{amsmath}
\usepackage{amssymb}
\usepackage{bbold}
\usepackage{mathtools}
\usepackage{amsthm}
\usepackage{xcolor}
\usepackage{bm}
\usepackage{enumitem}
\usepackage{multirow}

\usepackage[table]{xcolor}
\usepackage{listings}
\definecolor{codegreen}{rgb}{0,0.3,0}
\definecolor{codegray}{rgb}{0.5,0.5,0.5}
\definecolor{codepurple}{rgb}{0.58,0,0.82}
\definecolor{backcolour}{rgb}{0.95,0.95,0.92}
\lstdefinestyle{mystyle}{
    backgroundcolor=\color{backcolour},   
    commentstyle=\color{codegreen},
    keywordstyle=\color{magenta},
    numberstyle=\tiny\color{codegray},
    stringstyle=\color{codepurple},
    basicstyle=\ttfamily\footnotesize,
    breakatwhitespace=false,         
    breaklines=true,                 
    captionpos=b,                    
    keepspaces=true,                 
    numbers=left,                    
    numbersep=5pt,                  
    showspaces=false,                
    showstringspaces=false,
    showtabs=false,                  
    tabsize=2
}
\def\confName{CVPR}
\def\confYear{2027}

\title{LSLoRA: Leakage Suppression SVD-Based Low-Rank Adaptation for Reduced Forgetting}

\author{\textbf{Alessio Quercia} $^{1,2}$ \quad
\textbf{Luca Scharr} $^{3}$ \quad
\textbf{Qin Wang} $^{1,2}$ \quad
\textbf{Arya Bangun} $^{1}$ \\ \newline
\textbf{Ira Assent} $^{1,4}$ \quad
\textbf{Hanno Scharr} $^{1}$ \\ \newline
{$^{1}$ IAS-8, Forschungszentrum Juelich, Juelich, Germany} \\
{$^{2}$ Dept. of Computer Science, RWTH Aachen University, Aachen, Germany} \\ 
{$^{3}$ Dept. of Computer Science, University of Bern, Bern, Switzerland} \\ 
{$^{4}$ Dept. of Computer Science, Aarhus University, Aarhus, Denmark} \\ 
{\tt\small\{a.quercia,a.bangun,i.assent,h.scharr\}@fz-juelich.de, luca.scharr@unibe.ch}
}

\begin{document}

\maketitle

\begin{abstract}
    Pre-training on general data and adapting to specific tasks is central to machine learning, but fine-tuning all parameters becomes increasingly costly as models grow.
    This motivates low-rank adaptation methods such as LoRA, which fine-tune a low-dimensional subspace of each weight matrix. Although SVD-based initialization of these subspaces has been widely studied, existing strategies are inconsistent, and forgetting can follow a U-shaped pattern when adapting from leading to minor singular vectors due to noise spilling into frozen components.
    In this work, we formally characterize this forgetting behavior as spectral leakage: unintended updates to components outside the selected adaptation subspace. We propose LSLoRA, a plug-and-play method for SVD-based LoRA that suppresses spectral leakage by constraining updates to a subspace constructed from orthonormal bases of the weight matrix. LSLoRA includes two suppression strategies: Zero Suppression (ZS) and Expected Forgetting Suppression (EFS).
    In a comprehensive empirical evaluation on a variety of Computer Vision tasks, LSLoRA maintains competitive target-task performance while substantially reducing forgetting on the original task, often by more than 60\%, with only minor computational and memory overhead. Compared to competitors, it achieves superior performance-forgetting trade-offs.
\end{abstract}

\section{Introduction}
\label{Sec:Intro}

The rapid emergence of large-scale pre-trained models has transformed artificial intelligence across domains including natural language processing and computer vision. Foundation models, which may contain billions or even trillions of parameters, exhibit remarkable capabilities in representation learning and human-like content generation. However, deploying these models in real-world applications remains challenging due to substantial computational and memory requirements, particularly in continual learning scenarios where knowledge must be updated regularly.

Traditional fine-tuning of such pre-trained models for a target task updates all model parameters, leading to substantial computational and memory overhead that can be prohibitive in many settings \citep{quercia2025data}. For example, adapting a large language model to summarize medical literature or answer specialized clinical questions can require significant GPU memory and compute, making it difficult for organizations with limited resources to adopt them. This limitation becomes even more pronounced when the same model must be adapted to multiple downstream tasks, since each adaptation typically requires storing a separate model.

Parameter-Efficient Fine-Tuning (PEFT) methods have emerged as an effective and promising alternative to full fine-tuning, enabling large pre-trained models to be adapted to new tasks with substantially lower computational and memory overhead \citep{hu2021lora,liu2024dora,kopiczko2024vera,quercia20251lora,meng2024pissa,wang2024milora,quercia2026least,zaken2022bitfit,xie2023difffit,zhang2023adalora,buyukakyuz2024olora}. Among these methods, Low-Rank Adaptation (LoRA) \citep{hu2021lora} is one of the most influential approaches: it restricts updates to low-rank matrices inserted into the model, thereby preserving most of the pre-trained weights while training only a small number of additional parameters. This design not only improves efficiency but also helps retain the knowledge acquired during pre-training. As noted by \citep{biderman2024lora}, “\textit{LoRA learns less and forgets less},” highlighting its advantage in mitigating catastrophic forgetting, which is particularly valuable e.g. in continual learning settings, where pre-trained knowledge has to be retained.


\begin{figure*}
    \centering
    \includegraphics[width=0.5\linewidth]{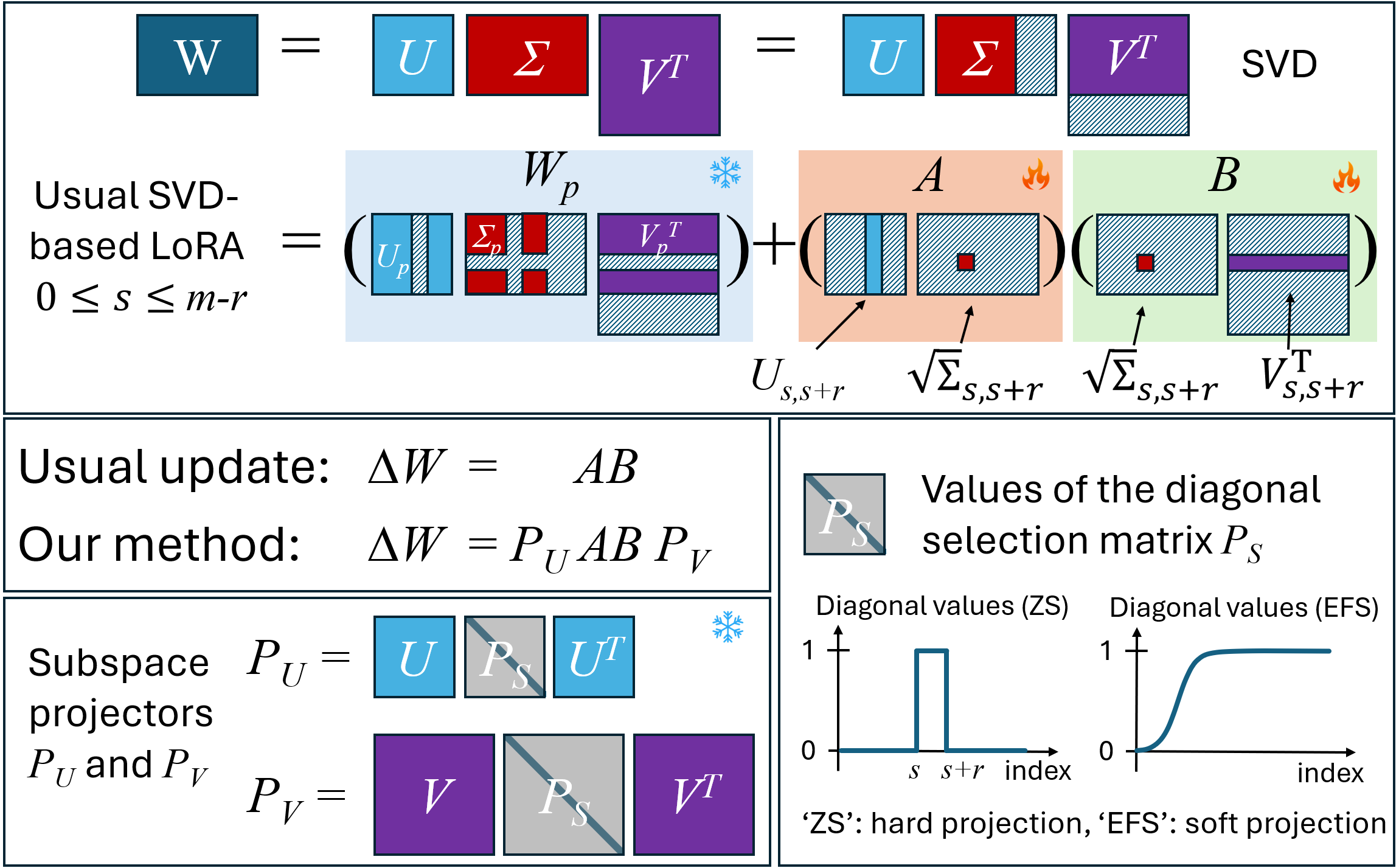}
    \hspace{4mm}\includegraphics[width=0.33\linewidth]{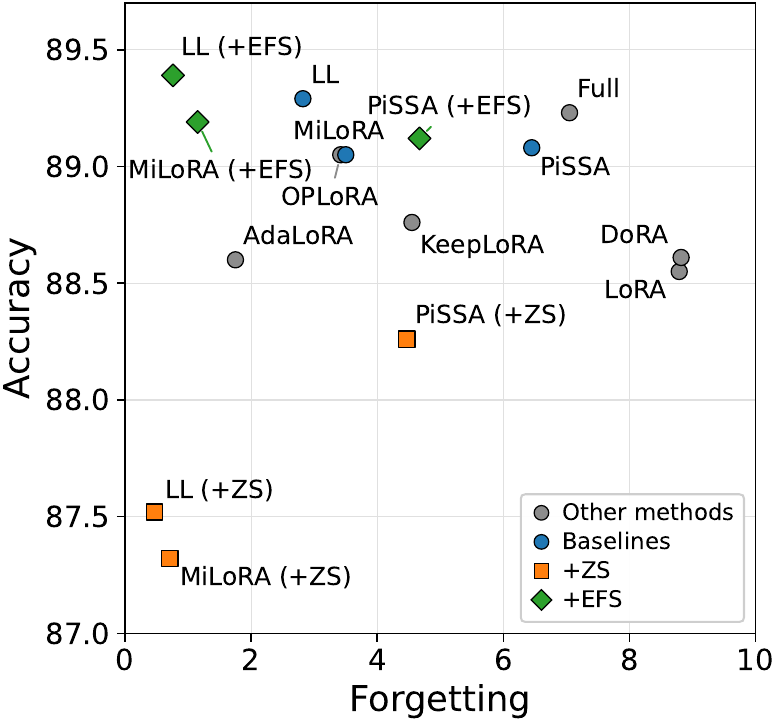}\hfill
    \caption{(Left) Our proposed method. We restrict usual LoRA updates $\Delta W$ by subspace projectors $P_U$ and $P_V$ constructed from weight-matrix SVD's $U$ and $V$, and hard or soft selection functions \textit{ZS} or \textit{EFS}, respectively. (Right) Mean Accuracy and Forgetting when fine-tuning baseline and our methods from an ImageNet1k pre-trained ViT-B to datasets in Table~\ref{tab:cls}. Upper left corner is best.}
    \label{fig:caltech101_highlight_methods}
\end{figure*}

LoRA has received considerable attention in the research community and has given rise to a range of follow-up methods. For example, DoRA \citep{liu2024dora} separates each weight into magnitude and directional components, while VeRA \citep{kopiczko2024vera} further reduces the number of trainable parameters by using shared random matrices together with lightweight learnable scaling vectors.  Other PEFT approaches explore different design choices altogether: BitFit \citep{zaken2022bitfit} updates only bias terms, whereas DiffFit \citep{xie2023difffit} targets diffusion-model adaptation through selective changes to scaling factors and biases.

Recent variants include PiSSA \citep{meng2024pissa}, which initializes LoRA modules using leading singular vectors to improve adaptation, and MiLoRA \citep{wang2024milora}, which leverages minor singular vectors to better preserve prior knowledge and reduce forgetting. MiLoRA explicitly studies the performance-forgetting trade-off and argues that PiSSA incurs greater forgetting because it fine-tunes the leading singular vectors of a pre-trained model, believed to encode the most important information, whereas the minor vectors are thought to capture long-tail or complementary information \citep{wang2024milora}.

Understanding and mitigating these trade-offs is important when fine-tuning foundation models to robustly preserve knowledge while specializing them to downstream tasks, particularly in continual learning \citep{wang2024comprehensive,verwimp2023continual} or multi-task \citep{vandenhende2021multi,zhang2021survey,quercia2025enhancing} settings. In these scenarios, models must keep adapting to new tasks or data distributions while preserving the knowledge acquired during pre-training, making it essential to balance plasticity and retention.

A recent study \citep{quercia2026least} of LoRA initialization methods using singular vectors, including notably PiSSA \citep{meng2024pissa} and MiLoRA \citep{wang2024milora}, determines performance-forgetting trade-offs at different singular vector ranges. Interestingly, it finds the best trade-offs not for leading (PiSSA) or trailing (MiLoRA), but rather intermediate vectors, with forgetting following a U-shaped pattern from leading to minor singular vectors with noise spilling into frozen components during training.
%
%
While this study provides empirical insights, it does not formally characterize the underlying phenomenon in order to explain it, identify the factors driving it, or predict when it will arise. Importantly, it does not propose a method for selecting vectors for fine-tuning. 

To address this gap, we propose LSLoRA (Leakage Suppression Low Rank Adaptation), a method for suppressing undesirable changes in fine-tuning to reduce forgetting, while retaining high performance. We offer a mathematical formalization to identify the governing principles behind learning-forgetting behavior. LSLoRA offers a novel plug-and-play solution for singular vector initialization methods by suppressing leakage originating from the unconstrained updates of LoRA modules. It translate learning-forgetting insights into a practical strategy for improving model performance and efficiency. Concretely, we propose two leakage suppression strategies: a hard suppression, named \textit{Zero Suppression} (or \textit{ZS}), suppressing leakage from all singular vectors but the fine-tuned ones, and a soft suppression, named \textit{Expected Forgetting Suppression} (or \textit{EFS}), where suppression is based on the expected forgetting of a given pre-trained model.

The main contributions of this paper are:
\begin{enumerate}[nosep]
    \item A formal characterization of forgetting in SVD-based LoRA adaptation as spectral leakage, identifying how unconstrained updates to singular components can degrade pre-trained knowledge.
    \item LSLoRA, a plug-and-play method that suppresses spectral leakage in SVD-based LoRA methods, reducing forgetting while preserving competitive performance on downstream tasks.
    \item Two complementary suppression strategies: Zero Suppression (ZS), which restricts updates to the selected spectral subspace, and Expected Forgetting Suppression (EFS), which modulates updates according to their expected forgetting.
    \item An extensive empirical evaluation across multiple vision tasks, showing that LSLoRA achieves favorable forgetting--performance trade-offs relative to existing SVD-based LoRA methods.
\end{enumerate}

\section{Related Work}
\label{Sec:RelatedWork}

Scaling foundation models to billions of parameters has expanded machine-learning capabilities across NLP and vision. However, full fine-tuning remains costly, requiring substantial resources for each adaptation \citep{quercia2025data}.

Parameter-Efficient Fine-Tuning (PEFT) offers a practical alternative by updating only a small subset of parameters while keeping the bulk of the pre-trained model fixed. Among PEFT methods, LoRA \citep{hu2021lora} is one of the most influential approaches: it restricts weight updates to low-rank matrices, often delivering performance close to that of full fine-tuning while using only a fraction of the trainable parameters and preserving more of the pre-trained knowledge. Biderman et al. \citep{biderman2024lora} summarize this advantage succinctly by noting that “LoRA learns less and forgets less.” Building on this idea, several variants have been proposed to improve adaptation, efficiency, or knowledge retention. For example, DoRA \citep{liu2024dora} separates weights into magnitude and direction components, while PiSSA \citep{meng2024pissa} and MiLoRA \citep{wang2024milora} initialize LoRA modules using leading and minor singular vectors, respectively, to favor either stronger adaptation or better preservation. OLoRA \citep{buyukakyuz2024olora} uses orthonormal initialization via QR decomposition to improve optimization. Other variants such as VeRA \citep{kopiczko2024vera} and 1LoRA \citep{quercia20251lora} push parameter reduction even further, adopting shared random matrices and highly compressed module-specific updates. In contrast with these fixed-rank LoRA methods, AdaLoRA \citep{zhang2023adalora} dynamically reallocates or prunes rank during training, making it more flexible and potentially better performing. On the other hand, QLoRA \citep{dettmers2023qlora} combines low-rank adaptation with 4-bit quantization for further memory savings. Beyond LoRA-based methods, BitFit \citep{zaken2022bitfit} updates only bias terms, whereas DiffFit \citep{xie2023difffit} targets diffusion model adaptation through selective tuning of scaling and bias parameters. 

More recently, OPLoRA \citep{xiong2026oplora} mitigated catastrophic forgetting by projecting LoRA updates into the orthogonal complement of the dominant singular subspace of the pretrained weights, whereas KeepLoRA \citep{luo2026keeplora} further improved continual learning by restricting LoRA updates to residual subspaces orthogonal to previously learned knowledge, thereby reducing interference with prior capabilities.
Contrary to OPLoRA, which preserves top pretrained components, LSLoRA suppresses SVD-induced spectral leakage. LSLoRA generalizes OPLoRA by supporting arbitrary suppression functions, avoiding additional hyperparameters, and achieving better performance forgetting trade-offs.

A recent study \citep{quercia2026least} analyses the family of approaches including PiSSA \citep{meng2024pissa} and MiLoRA \citep{wang2024milora}, studying LoRA SVD initialization at varying singular vector ranges. The study suggests that the most favorable trade-offs are often found among intermediate singular vectors. In contrast, fine-tuning the leading singular vectors, as in PiSSA, directly alters the dominant directions of the pre-trained representation, while focusing on the minor singular vectors, as in MiLoRA, can still induce substantial changes in those same dominant directions. 
While \citep{quercia2026least} offers insights into the performance-forgetting trade-offs of these initialization methods, it does not mathematically characterize the observed U-shaped forgetting phenomenon, explain how it arises, or propose a method to address its root cause.
In contrast, we formulate this phenomenon as spectral leakage into singular vectors during training and propose LSLoRA, a method for suppressing leakage originating from unconstrained LoRA updates. We further validate that LSLoRA substantially reduces forgetting through extensive empirical evaluation.

\section{Spectral analysis of LoRA and forgetting}
\label{sec:spectral_forgetting}

Building on recent empirical observations of a U-shaped forgetting pattern \citep{quercia2026least}, we formalize forgetting during LoRA fine-tuning as spectral leakage: task-specific updates leak into pre-trained singular directions, perturbing components that are important for previously learned tasks. We propose LSLoRA, which constrains the update spectrum through a suppression function, thereby suppressing leakage into sensitive singular directions.
Unlike the contemporary OPLoRA \citep{xiong2026oplora}, which preserves a fixed set of top pre-trained singular components, LSLoRA uses a flexible suppression function to determine the retained spectrum. This function is estimated cheaply by zeroing groups of SVD components in the pre-trained model and measuring the resulting expected forgetting curve, allowing task-adaptive spectral suppression without explicit rank selection.

\subsection{Setup and spectral initialization}
\label{subsec:setup}

We study forgetting through the spectral structure of low-rank adaptation. Let
$W \in \mathbb{R}^{m \times n}$ be a pre-trained weight matrix with singular
value decomposition
\begin{equation}
    W = U \Sigma V^\top = \sum_{i} \sigma_i u_i v_i^\top,
\end{equation}
where $U \in \mathbb{R}^{m \times m}$ and $V \in \mathbb{R}^{n \times n}$ are
orthogonal matrices, $u_i$ and $v_i$ their respective $i^\text{th}$ column,
and $\Sigma \in \mathbb{R}^{m \times n}$ a matrix that contains the singular values in descending order on its diagonal and 0 elsewhere.
Following \cite{meng2024pissa,wang2024milora,quercia2026least}, we decompose $W$ into a frozen pre-trained component $W_p$ and an initial trainable component $\Delta W_0$,
\begin{equation}
    W = W_p + \Delta W_0,
\end{equation}
where we choose $\Delta W_0=\sum_{i=s}^{s+r-1}\sigma_i u_i v_i^\top$, with $r \ll \min\{m,n\}$, to be a spectral block of $W$. For a more compact notation, let
$\mathcal{I} = \{s, \dots, s+r-1\}$ denote the selected rank interval,  and define
\begin{gather}
    \label{eq:interval_index}
    \Delta W_0  = \sum_{i=s}^{s+r-1}\sigma_i u_i v_i^\top =: U_{\mathcal{I}} \Sigma_{\mathcal{I}} V_{\mathcal{I}}^\top, \notag \\ 
    W_p := W - \Delta W_0.
\end{gather}

As in LoRA, we parameterize the trainable update as
\begin{equation}
    \Delta W = AB,
    \qquad
    A \in \mathbb{R}^{m \times r},
    \quad
    B \in \mathbb{R}^{r \times n},
\end{equation}
and initialize the factors such that $AB = \Delta W_0$, namely
\begin{equation}
\label{eq:lora_init}
    A = U_{\mathcal{I}} \Sigma_{\mathcal{I}}^{1/2},
    \qquad
    B = \Sigma_{\mathcal{I}}^{1/2} V_{\mathcal{I}}^\top.
\end{equation}
This initialization places the update on a specific spectral block of the
pre-trained weight matrix.

\subsection{Spectral leakage as a mechanism for forgetting}
\label{subsec:leakage}

Our key observation here is that this spectral support is generally not preserved
during training. To see this, express the update $\Delta W$ in the singular basis of $W$, $\widetilde{\Delta} = U^\top \Delta W V$.
As shown in \cite{quercia2026least}, the matrix $\widetilde{\Delta}$ is in
general neither diagonal nor restricted to the initial interval
$\mathcal{I} \times \mathcal{I}$. In other words, although the update is
initialized on a selected set of singular directions, optimization can move it
outside that subspace.
We note that this has an important consequence for forgetting. Even when $W_p$ is frozen, the effective update $\Delta W$ can still modify singular directions associated with the frozen component, leading to unintended forgetting.

Quercia et al.\ \cite{quercia2026least} investigate the effect of updating individual singular vectors to forgetting. They zero out the $i$-th singular vector of the pre-trained model, evaluate on the prior data, and compute the resulting forgetting value $f_i$. This is normalized to \textit{normalized expected forgetting}:
\begin{equation}
    p_i = f_i / \max_j(f_j) \label{eq:expected_forgetting}
\end{equation}
They find that $p_i\approx 1$ for small $i$, and orders of magnitude smaller for large $i$. Consequently, if forgetting is dominated by changes in the leading
singular directions of $W$, as observed in \cite{quercia2026least}, then spectral leakage
provides a natural explanation for why LoRA variants such as MiLoRA \cite{wang2024milora} can still forget, even though $\Delta W_0$ is initialized on the spectral tail of $W$, i.e.\ $\mathcal{I} = \{\min\{m,n\}-r+1, \dots, \min\{m,n\}\}$, which was assumed to lead to only negligible forgetting.

This view yields a concrete hypothesis for our proposed method: we can decrease forgetting by reducing spectral leakage into the leading singular directions.

\subsection{Projected updates in the singular basis}
\label{subsec:projected_updates}

Motivated by this observation, we explicitly constrain updates to a chosen
set of singular directions $\mathcal{S} = \{s, \dots, s+r-1\}$. For example, choosing $s=\min\{m,n\}-r+1$ allows adaptation only in the spectral
tail, while protecting the leading singular directions. 
A natural choice is $\mathcal{S} = \mathcal{I}_{\mathcal{K}}$,
where $\mathcal{I}_{\mathcal{K}}$ is the indicator function that selects
a specified slice $\mathcal{K}$ of the singular-value diagonal:
\[
\mathcal{I}_{\mathcal{K}}(i) =
\begin{cases}
1, & i \in \mathcal{K}, \\
0, & \text{otherwise}.
\end{cases}
\]

Let $U_{\mathcal{S}}$ and $V_{\mathcal{S}}$ denote the singular vectors indexed by $\mathcal{S}$ using notation from Eq.\ \ref{eq:interval_index}. We define the projected update
\begin{equation}
\label{eq:projected_update}
    \Delta W_{\mathcal{S}}
    =
    U_{\mathcal{S}} U_{\mathcal{S}}^\top
    \, \Delta W \,
    V_{\mathcal{S}} V_{\mathcal{S}}^\top.
\end{equation}
Equivalently, in the singular basis, this operation removes all rows and columns
outside $\mathcal{S}$. Hence, $\Delta W_{\mathcal{S}}$ can only modify the
selected singular directions, while the complementary directions remain untouched.
We write this projection using diagonal selection matrices $P_{\mathcal{S}}$ with components $p_{ii}=1$ for $i\in\mathcal{S}$, $p_{ij} = 0$ else. Eq.~\eqref{eq:projected_update}
is equivalent to
\begin{gather}\label{eq:subspace_projection}
    \Delta W_{\mathcal{S}}
    = P_U \, \Delta W \, P_V \notag \\
    \text{with}\quad
    P_U = U P_{\mathcal{S}} U^\top
    \quad\text{and}\quad
    P_V = V P_{\mathcal{S}} V^\top,
\end{gather}
where we sloppily use $P_{\mathcal{S}}$ for $P_{\mathcal{S}}\in \mathbb{R}^{m \times m}$ as well as for $P_{\mathcal{S}}\in \mathbb{R}^{n \times n}$; they share the same definition.

Thus, with $P_S$, we obtain a direct mechanism for reducing forgetting. We propose two strategies for $P_S$, leading to strict or soft suppression of spectral leakage, respectively: 
\begin{itemize}
    \item \textbf{Zero Suppression} (or \textbf{ZS}): $P_S \in \{0,1\}$, where $P_{S,ii}=1$ for $i\in\mathcal{S}$, i.e.\ for singular vectors to fine-tune, and $P_{S,ii}=0$ else. ZS thus strictly suppresses all changes to singular vectors outside $\mathcal{S}$ that are supposed to be frozen, and only retains changes to the singular vectors requiring gradient updates.
    \item \textbf{Expected Forgetting Suppression} 
    (or \textbf{EFS}): $P_S\in [0,1]$, where $P_{S,ii}=1$ for $i\in\mathcal{S}$, i.e.\ for singular vectors to fine-tune, as above. However, we set $P_{S,ii}=1-p_i$ for $i\notin\mathcal{S}$, where $p_i\in[0,1]$ is the normalized expected forgetting from Eq.~\ref{eq:expected_forgetting}. EFS thus dampens updates to singular vectors that are expected to lead to higher forgetting, while still allowing some spectral leakage. 
\end{itemize}
In practice, \textit{ZS} provides stronger suppression but less flexibility, as it prevents adaptation of components outside $\mathcal{S}$, whereas \textit{EFS} retains limited spectral leakage and can therefore better accommodate changes needed for the downstream task.
Hence, our method boils down to use $   \Delta W_{\mathcal{S}}$ from Eq.~\ref{eq:subspace_projection}
instead of $\Delta W$ from the underlying baseline LoRA method. See Figure \ref{fig:caltech101_highlight_methods}, left, for a method overview.



\begin{figure*}[t]
    \centering
    \includegraphics[width=0.32\linewidth]{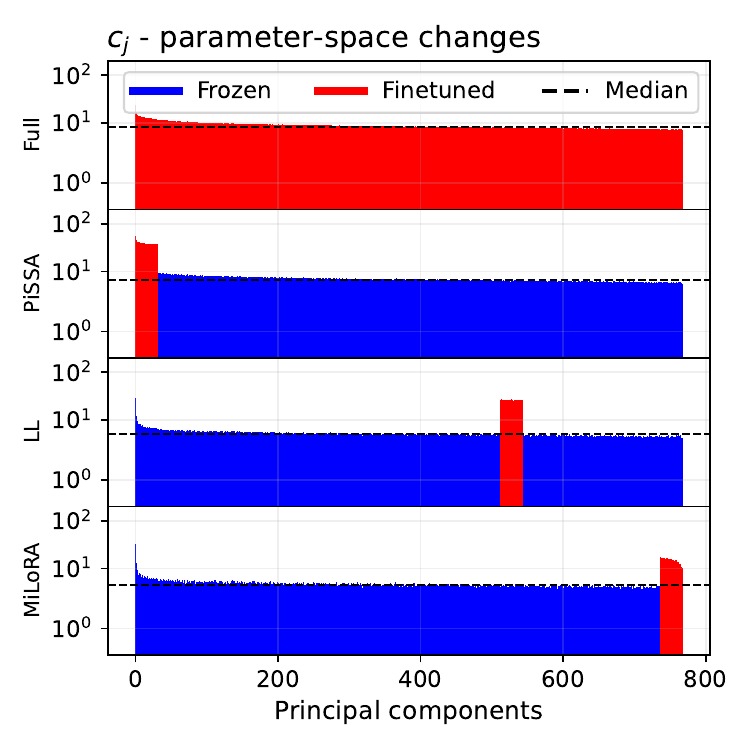}
    \hspace{1mm}
    \includegraphics[width=0.32\linewidth]{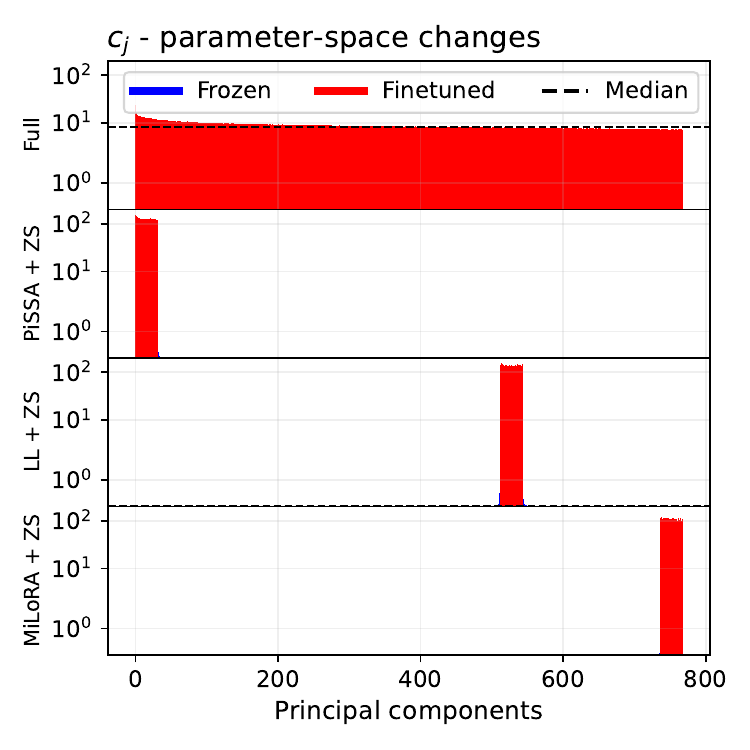}
    \hspace{1mm}
    \includegraphics[width=0.32\linewidth]{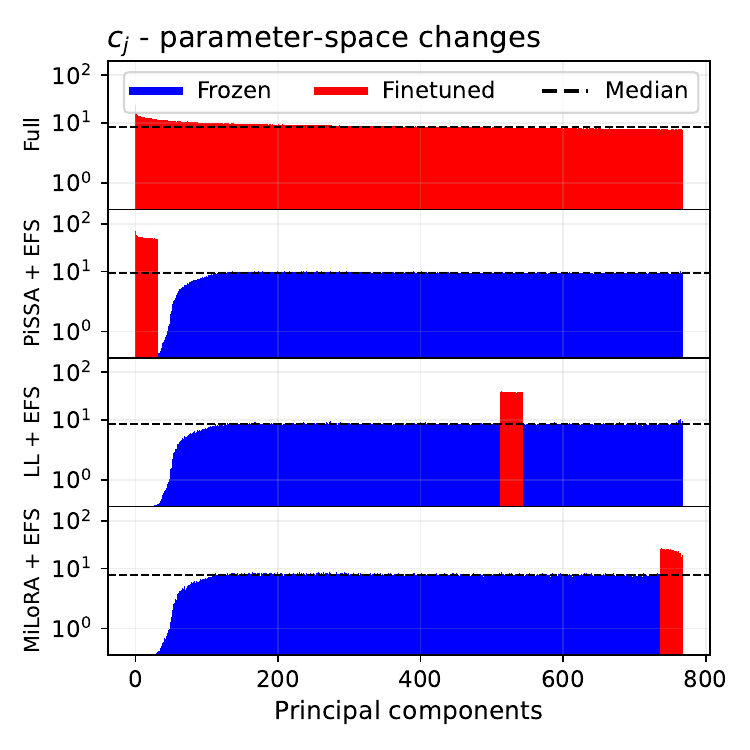}
    \caption{(ImageNet1k $\rightarrow$ Caltech101). From top to bottom, changes $c_j$ to the parameter space as defined in Eq.~\ref{eq:delta_total}, when fine-tuning a ViT-B from ImageNet1k to Caltech101 using Full, PiSSA, LL and MiLoRA. Full fine-tuning is always reported as baseline on top. From left to right we display default methods, LSLoRA  with \textit{ZS} and LSLoRA with \textit{EFS}.}
    \label{fig:in_caltech101_params}
\end{figure*}



\subsection{Singular vector analysis}
We present an in-depth analysis to highlight our suppression mechanisms in parameter space, following \citep{quercia2026least}%
, before confirming LSLoRA gains in the empirical evaluation.

Let $W_0$ and $W_{s,s+r}$ be the weight matrices of the considered pre-trained model before and after fine-tuning of components between $s$ and $s+r$. To study the forgetting behavior depending on which components are fine-tuned, we analyze the changes to the parameters after fine-tuning in principal component space. Concretely, we compute the SVD of the original weight matrix $W_0$ 
\begin{equation}
    W_0 = U_{W_0} \Sigma_{W_0} V_{W_0}^T
\end{equation}
and then we project the fine-tuned weight matrix $W_{s,s+r}$ into its coordinate system 
\begin{equation}
    \Sigma_{W_{s,s+r}} = U_{W_0}^T W_{s,s+r} V_{W_0}
\end{equation}
where $\Sigma_{W_{s,s+r}}$ corresponds to $\Sigma_{W_0}$ after fine-tuning. We denote the changes as
\begin{equation}\label{eq:Delta_Sigma_W}
    \Delta \Sigma_W = | \Sigma_{W_0} - \Sigma_{W_{s,s+r}} |.
\end{equation} 


We measure the change associated with component $j$ as the sum row- and colomun-wise L2 norms of $\Delta\Sigma_W$, counting the diagonal entry once:
\begin{equation}
    c_j
    =
    \sqrt{
        \sum_i (\Delta\Sigma_W)_{ji}^{2}
        +
        \sum_{i \neq j} (\Delta\Sigma_W)_{ij}^{2}
    }.
    \label{eq:delta_total}
\end{equation}
Figure~\ref{fig:in_caltech101_params} summarizes parameter changes between the pre-trained and fine-tuned models when fine-tuning different singular-vector slices: all parameters, 0--32 (PiSSA), 512--544 (LL, \cite{quercia2026least}), and 736--768 (MiLoRA). From left to right, we show default methods, LSLoRA with Zero Suppression (ZS), and Expected Forgetting Suppression (EFS). Corresponding Caltech101 results are reported in Table~\ref{tab:cls}.

We observe that our suppression mechanisms successfully suppress leakage to singular vectors that are supposed to be unchanged. In particular, ZS suppresses leakage completely (up to multiplication noise), enabling finetuning of the selected singular values only, whereas EFS allows for some leakage in intermediate and last singular vectors. 

\section{Experiments}
\label{Sec:Experiments}



We assess the effectiveness and robustness of our proposed LSLoRA method with its two strategies (ZS and EFS) across both vision and language domains, comparing them against recent LoRA methods comparable number of parameters for fair comparison: LoRA \citep{hu2021lora}, DoRA \citep{liu2024dora}, AdaLoRA \citep{zhang2023adalora}, OPLoRA \citep{xiong2026oplora}, KeepLoRA \citep{luo2026keeplora}, PiSSA \citep{meng2024pissa}, MiLoRA \citep{wang2024milora}, and fine-tuning of intermediate components \citep{quercia2026least} (here denoted LL). For the latter, we use $512$ singular vectors as suggested in the paper as default, and  $768$ singular vectors for the larger DINOv2 (ViT-L) \citep{quercia2026least}. For classification and segmentation cases, we compute forgetting as absolute difference of accuracies evaluated on ImageNet1k \citep{imagenet15russakovsky} before and after fine-tuning. For monocular depth estimation we compute it as absolute difference of losses on the pre-trained dataset after and before fine-tuning. 
For all experiments, we report mean and standard deviation of 4 independent runs. Hardware and training details are reported in Appendices \ref{sec:app_hardware} and \ref{sec:app_training}. \textit{EFS} curves are reported in Appendix~\ref{app:expected_forgetting}. Extended tables, including standard deviations or competitor results, as well as additional results, are provided in the Appendix.

We evaluate on a broad spectrum of image classification test cases, including models and datasets of varying scale, complexity, and number of classes. We additionally include two Monocular Depth Estimation cases where we fine-tune a pre-trained indoor model to outdoor, and vice versa. Lastly, we evaluate semantic segmentation (ADE20K and Cityscapes) and video segmentation (DAVIS and VIP).


\begin{table*}[t]
    \setlength{\tabcolsep}{3pt} 
    \scriptsize
    \centering
    \caption{Accuracy and forgetting of an Imagenet1k pre-trained ViT-B fine-tuned to various classification datasets. Superscripts show average percentage \textcolor{green!80!black}{gains} and \textcolor{red!75!black}{losses} of our LSLoRA strategies \textit{ZS} and \textit{EFS} on top of baselines. We highlight $\textbf{best}$ and \underline{second best} results.}
    \begin{tabular}{lcccccccccccc}
    \toprule
    Methods & \multicolumn{2}{c}{CIFAR10} & \multicolumn{2}{c}{CIFAR100} & \multicolumn{2}{c}{DTD} & \multicolumn{2}{c}{Caltech101} & \multicolumn{2}{c}{Caltech256} & \multicolumn{2}{c}{Food101} \\
     & Acc\,$\!^{\scriptstyle \uparrow}$ & Forg\,$\!^{\scriptstyle \downarrow}$ & Acc\,$\!^{\scriptstyle \uparrow}$ & Forg\,$\!^{\scriptstyle \downarrow}$ & Acc\,$\!^{\scriptstyle \uparrow}$ & Forg\,$\!^{\scriptstyle \downarrow}$ & Acc\,$\!^{\scriptstyle \uparrow}$ & Forg\,$\!^{\scriptstyle \downarrow}$ & Acc\,$\!^{\scriptstyle \uparrow}$ & Forg\,$\!^{\scriptstyle \downarrow}$ & Acc\,$\!^{\scriptstyle \uparrow}$ & Forg\,$\!^{\scriptstyle \downarrow}$ \\
    \midrule
    Full & $98.84$ & $3.96$ & $92.61$ & $6.15$ & $78.80$ & $9.89$ & $91.61$ & $11.71$ & $93.56$ & $14.18$ & $89.76$ & $4.98$ \\
    LoRA & $99.01$ & $4.34$ & $92.70$ & $6.51$ & $76.87$ & $19.71$ & $92.07$ & $15.62$ & $93.94$ & $11.58$ & $89.98$ & $6.51$ \\
    DoRA & $99.01$ & $4.15$ & $92.72$ & $6.48$ & $76.93$ & $19.88$ & $\underline{92.14}$ & $15.64$ & $93.94$ & $11.63$ & $89.99$ & $6.67$ \\
    AdaLoRA & $\bm{99.07}$ & $2.61$ & $93.01$ & $3.08$ & $\bm{79.45}$ & $3.28$ & $91.41$ & $1.66$ & $\underline{94.60}$ & $2.70$ & $\bm{90.19}$ & $2.48$ \\
    OPLoRA & $98.97$ & $2.37$ & $92.91$ & $2.92$ & $78.48$ & $7.14$ & $91.86$ & $4.10$ & $94.10$ & $4.05$ & $89.84$ & $3.01$ \\
    KeepLoRA & $99.00$ & $1.97$ & $\bm{93.18}$ & $2.03$ & $74.14$ & $17.88$ & $\bm{92.18}$ & $3.37$ & $94.24$ & $2.56$ & $\underline{90.18}$ & $1.41$ \\
    \midrule
    PiSSA & $\underline{99.02}$ & $5.45$ & $93.04$ & $8.23$ & $77.46$ & $11.03$ & $91.74$ & $7.24$ & $93.87$ & $8.46$ & $89.75$ & $7.01$ \\
    LL & $\underline{99.02}$ & $1.71$ & $93.08$ & $2.54$ & $78.72$ & $5.63$ & $91.57$ & $3.48$ & $94.52$ & $4.78$ & $90.05$ & $2.75$ \\
    MiLoRA & $99.00$ & $2.14$ & $92.95$ & $3.39$ & $78.40$ & $6.20$ & $91.83$ & $5.81$ & $94.47$ & $6.43$ & $90.07$ & $3.40$ \\
    \midrule
    PiSSA + ZS & $98.97$ & $7.33$ & $92.48$ & $3.99$ & $77.25$ & $8.36$ & $91.69$ & $3.37$ & $94.32$ & $1.71$ & $89.33$ & $4.23$ \\
    LL + ZS & $98.75$ & $0.73$ & $92.15$ & $0.87$ & $78.05$ & $\bm{0.93}$ & $91.45$ & $\bm{0.03}$ & $94.36$ & $\underline{0.08}$ & $88.95$ & $\underline{0.49}$ \\
    MiLoRA + ZS & $98.83$ & $1.45$ & $92.11$ & $0.95$ & $78.11$ & $2.03$ & $91.40$ & $\underline{0.25}$ & $94.13$ & $\bm{-0.16}$ & $88.91$ & $\bm{0.37}$ \\
    PiSSA + EFS & $98.99$ & $5.28$ & $93.07$ & $5.99$ & $77.66$ & $7.95$ & $91.99$ & $5.50$ & $94.16$ & $6.28$ & $89.74$ & $4.86$ \\
    LL + EFS & $98.97$ & $\underline{0.35}$ & $\underline{93.15}$ & $\bm{0.25}$ & $78.87$ & $\underline{1.33}$ & $91.90$ & $1.08$ & $\bm{94.76}$ & $1.99$ & $\underline{90.18}$ & $0.68$ \\
    MiLoRA + EFS & $98.95$ & $\bm{0.25}$ & $92.93$ & $\underline{0.44}$ & $\underline{79.08}$ & $3.16$ & $92.06$ & $2.06$ & $94.49$ & $2.18$ & $90.12$ & $0.64$ \\
    \bottomrule
    \end{tabular}
    
    \begin{tabular}{lcccccccccc|>{\hspace{1.5pt}\arraybackslash}p{6.2em}>{\arraybackslash}p{4.5em}}
    \toprule
    Methods & \multicolumn{2}{c}{O. Pets} & \multicolumn{2}{c}{O. Flowers} & \multicolumn{2}{c}{S. Cars} & \multicolumn{2}{c}{S. Dogs} & \multicolumn{2}{c}{FGVC Aircraft} & \multicolumn{2}{c}{Average} \\
     & Acc\,$\!^{\scriptstyle \uparrow}$ & Forg\,$\!^{\scriptstyle \downarrow}$ & Acc\,$\!^{\scriptstyle \uparrow}$ & Forg\,$\!^{\scriptstyle \downarrow}$ & Acc\,$\!^{\scriptstyle \uparrow}$ & Forg\,$\!^{\scriptstyle \downarrow}$ & Acc\,$\!^{\scriptstyle \uparrow}$ & Forg\,$\!^{\scriptstyle \downarrow}$ & Acc\,$\!^{\scriptstyle \uparrow}$ & Forg\,$\!^{\scriptstyle \downarrow}$ & Acc\,$\!^{\scriptstyle \uparrow}$ & Forg\,$\!^{\scriptstyle \downarrow}$ \\
    \midrule
    Full & $92.93$ & $5.30$ & $98.38$ & $3.49$ & $\bm{83.51}$ & $8.82$ & $87.58$ & $2.69$ & $\bm{73.93}$ & $6.34$ & $89.23$ & $7.05$ \\
    LoRA & $92.95$ & $6.62$ & $98.76$ & $4.49$ & $80.77$ & $12.13$ & $90.08$ & $0.43$ & $66.89$ & $8.70$ & $88.55$ & $8.79$ \\
    DoRA & $92.98$ & $6.56$ & $98.77$ & $4.52$ & $80.87$ & $12.28$ & $90.06$ & $0.44$ & $67.29$ & $8.73$ & $88.61$ & $8.82$ \\
    AdaLoRA & $\bm{93.83}$ & $0.58$ & $99.14$ & $\bm{-0.36}$ & $78.80$ & $2.85$ & $\bm{91.52}$ & $\bm{-0.44}$ & $63.53$ & $0.79$ & $88.60$ & $1.75$ \\
    OPLoRA & $93.44$ & $3.25$ & $99.11$ & $1.45$ & $81.64$ & $4.81$ & $89.90$ & $0.79$ & $69.25$ & $3.73$ & $89.05$ & $3.42$ \\
    KeepLoRA & $93.40$ & $3.04$ & $98.08$ & $2.93$ & $81.87$ & $7.86$ & $90.34$ & $0.55$ & $69.73$ & $6.41$ & $88.76$ & $4.55$ \\
    \midrule
    PiSSA & $93.28$ & $4.55$ & $99.00$ & $2.25$ & $81.83$ & $9.55$ & $89.93$ & $0.81$ & $\underline{71.00}$ & $6.41$ & $89.08$ & $6.45$ \\
    LL & $93.72$ & $2.09$ & $99.17$ & $0.71$ & $81.97$ & $4.38$ & $90.73$ & $-0.02$ & $69.68$ & $2.92$ & $\underline{89.29}$ & $2.82$ \\
    MiLoRA & $93.39$ & $2.11$ & $99.09$ & $0.87$ & $81.14$ & $4.87$ & $90.67$ & $-0.09$ & $68.50$ & $3.35$ & $89.05$ & $3.50$ \\
    \midrule
    PiSSA + ZS & $93.40$ & $2.88$ & $99.13$ & $1.08$ & $77.65$ & $8.90$ & $91.09$ & $0.49$ & $65.57$ & $6.86$ & $88.26^{\textcolor{red!75!black}{ -1\%}}$ & $4.47^{\textcolor{green!80!black}{ -31\%}}$ \\
    LL + ZS & $93.71$ & $\bm{0.08}$ & $\underline{99.24}$ & $-0.01$ & $74.36$ & $\underline{1.50}$ & $91.44$ & $-0.20$ & $60.30$ & $\bm{0.63}$ & $87.52^{\textcolor{red!75!black}{ -2\%}}$ & $\bm{0.47}^{\textcolor{green!80!black}{ -83\%}}$ \\
    MiLoRA + ZS & $93.40$ & $\underline{0.41}$ & $99.18$ & $0.04$ & $73.39$ & $1.80$ & $\underline{91.51}$ & $\underline{-0.26}$ & $59.52$ & $0.90$ & $87.32^{\textcolor{red!75!black}{ -2\%}}$ & $\underline{0.71}^{\textcolor{green!80!black}{ -80\%}}$ \\
    PiSSA + EFS & $93.18$ & $3.53$ & $99.05$ & $1.03$ & $82.05$ & $6.23$ & $89.99$ & $0.46$ & $70.48$ & $4.27$ & $89.12^{\textcolor{green!80!black}{ +0.1\%}}$ & $4.67^{\textcolor{green!80!black}{ -28\%}}$ \\
    LL + EFS & $\underline{93.79}$ & $0.56$ & $\bm{99.33}$ & $\underline{-0.05}$ & $\underline{82.08}$ & $\bm{1.42}$ & $90.89$ & $-0.03$ & $69.40$ & $\underline{0.77}$ & $\bm{89.39}^{\textcolor{green!80!black}{ +0.1\%}}$ & $0.76^{\textcolor{green!80!black}{ -73\%}}$ \\
    MiLoRA + EFS & $93.50$ & $1.15$ & $99.22$ & $0.13$ & $81.42$ & $1.64$ & $90.89$ & $-0.01$ & $68.38$ & $0.97$ & $89.19^{\textcolor{green!80!black}{ +0.2\%}}$ & $1.15^{\textcolor{green!80!black}{ -67\%}}$ \\
    \bottomrule
    \end{tabular}
    \label{tab:cls}
\end{table*}

\subsection{Image Classification}
We evaluate the impact on performance and forgetting of fine-tuning state-of-the-art LoRA methods on an ImageNet1k pre-trained ViT-B to a variety of image classification datasets: CIFAR-10 \citep{krizhevsky2009learning}, CIFAR-100 \citep{krizhevsky2009learning}, DTD \citep{cimpoi2014describing}, Caltech-101 \citep{fei2007one}, Caltech-256 \citep{griffin2007caltech256}, Food-101 \citep{bossard2014food}, Oxford-IIIT Pets \citep{parkhi2012cats}, Oxford Flowers 102 \citep{nilsback2008automated}, Stanford Cars \citep{krause20133d}, Stanford Dogs \citep{khosla2011novel}, FGVC Aircraft \citep{maji2013fine}. In particular, we always use rank $r=32$, and we study our LSLoRA method on the principal component-based methods for initializing LoRA methods PiSSA \citep{meng2024pissa}, MiLoRA \citep{wang2024milora} and LL \citep{quercia2026least}.  

Table~\ref{tab:cls} displays a summary of the results for all considered methods and datasets (for results including variances see Appendix \ref{sec:app_image_classification}). It shows that our LSLoRA strategies ZS and EFS generally lead to a decrease in forgetting for all methods they are applied to, at little to no cost for the performance on the new task. In particular, \textit{ZS} leads to the smallest forgetting with only minor degradation in performance on the new task, whereas \textit{EFS} reduces the forgetting by up to $73\%$ at no cost for the main task, where it even slightly increases the performance. 
%
These results confirm that our method prevents damage to pre-trained models by suppressing spectral leakage. PiSSA-like methods adapt well but interfere with the principal subspace and thus forget more, whereas highly constrained approaches such as OPLoRA reduce forgetting at the cost of plasticity. Our method instead balances the two, suppressing spectral leakage without overly restricting adaptation.


\subsubsection{Pre-warming the classification head}
We further examine the best-performing image-classification methods—PiSSA \citep{meng2024pissa}, LL \citep{quercia2026least}, and MiLoRA \citep{wang2024milora}—to test whether forgetting may partly stem from the randomly initialized classification head backpropagating noise into the LoRA modules early in training. We therefore warm up the head for 10 epochs before continuing LoRA training for 200 epochs.
As shown in Table~\ref{tab:cls_warmup} in Appendix, head warm-up reduces forgetting somewhat, but both LSLoRA strategies yield a further substantial reduction. In particular, \textit{ZS} achieves the largest forgetting reduction at some cost to target-task performance, whereas \textit{EFS} reduces forgetting without sacrificing performance.

\subsubsection{Larger classification backbone}
We additionally analyse LSLoRA fine-tuning strategies for the best performing baselines PiSSA \citep{meng2024pissa}, LL \citep{quercia2026least} and MiLoRA \citep{wang2024milora} with respect to a larger classification backbone, specifically the bigger DINOv2 (ViT-L), fine-tuned to Imagenet1k. We report the results in Table~\ref{tab:dinov2_cls_detail} in Appendix, where we make similar observations as before: our LSLoRA method leads to reduced forgetting at little to no cost. In this case, \textit{ZS} offers a particularly attractive trade-off, as it leads to about $2\times$ the forgetting decrease of \textit{EFS} at less than $1\%$ loss in performance on the target task.

\begin{table*}[tb]
    \setlength{\tabcolsep}{3pt} 
    \centering
    \scriptsize
    \caption{Results when fine-tuning a pre-trained DepthAnything model from indoor (NYU) to outdoor (KITTI) scenes, and vice versa. We report Root Mean Square Error (RMSE) and respective forgetting (RMSE Forg), and Absolute Relative Error (AbsRel) and respective forgetting (AbsRel Forg). Superscripts show average percentage \textcolor{green!80!black}{gains} and \textcolor{red!75!black}{losses} of our LSLoRA strategies \textit{ZS} and \textit{EFS} on top of baselines. We highlight $\textbf{best}$, \underline{second best} results.}
    \begin{tabular}{l cccc cccc}
    \toprule
    & \multicolumn{4}{c}{NYU $\rightarrow$ KITTI} & \multicolumn{4}{c}{KITTI $\rightarrow$ NYU} \\
    \cmidrule(lr){2-5} \cmidrule(lr){6-9}
    Start & RMSE\,$\!^{\scriptstyle \downarrow}$ & RMSE Forg\,$\!^{\scriptstyle \downarrow}$ & AbsRel\,$\!^{\scriptstyle \downarrow}$ & AbsRel Forg\,$\!^{\scriptstyle \downarrow}$ & RMSE\,$\!^{\scriptstyle \downarrow}$ & RMSE Forg\,$\!^{\scriptstyle \downarrow}$ & AbsRel\,$\!^{\scriptstyle \downarrow}$ & AbsRel Forg\,$\!^{\scriptstyle \downarrow}$ \\
    \midrule
    PiSSA
     & $2.0805_{\pm0.0041}$ & $0.1980_{\pm0.0070}$ & $0.0504_{\pm0.0001}$ & $0.0907_{\pm0.0022}$
     & $0.2286_{\pm0.0004}$ & $0.5040_{\pm0.0253}$ & $0.0605_{\pm0.0001}$ & $0.0681_{\pm0.0033}$ \\
    LL
     & $2.1580_{\pm0.0025}$ & $0.0413_{\pm0.0014}$ & $0.0529_{\pm0.0001}$ & $0.0180_{\pm0.0007}$
     & $0.2370_{\pm0.0002}$ & $0.3598_{\pm0.0083}$ & $0.0632_{\pm0.0003}$ & $0.0500_{\pm0.0011}$ \\
    MiLoRA
     & $2.1613_{\pm0.0003}$ & $0.0434_{\pm0.0006}$ & $0.0532_{\pm0.0000}$ & $0.0147_{\pm0.0003}$
     & $0.2375_{\pm0.0001}$ & $0.5023_{\pm0.0088}$ & $0.0631_{\pm0.0002}$ & $0.0688_{\pm0.0012}$ \\
    \midrule
    PiSSA + ZS
     & $2.2052_{\pm0.0073}^{{\color{red!75!black} +6.0\%}}$ & $0.0442_{\pm0.0029}^{{\color{green!80!black} -77.7\%}}$ & $0.0544_{\pm0.0001}^{{\color{red!75!black} +7.9\%}}$ & $0.0188_{\pm0.0015}^{{\color{green!80!black} -79.3\%}}$
     & $0.2439_{\pm0.0002}^{{\color{red!75!black} +6.7\%}}$ & $0.5857_{\pm0.0231}^{{\color{red!75!black} +16.2\%}}$ & $0.0650_{\pm0.0002}^{{\color{red!75!black} +7.4\%}}$ & $0.0806_{\pm0.0031}^{{\color{red!75!black} +18.4\%}}$ \\
    LL + ZS
     & $2.3025_{\pm0.0039}^{{\color{red!75!black} +6.7\%}}$ & $0.0013_{\pm0.0000}^{{\color{green!80!black} -96.9\%}}$ & $0.0578_{\pm0.0001}^{{\color{red!75!black} +9.3\%}}$ & $0.0004_{\pm0.0000}^{{\color{green!80!black} -97.8\%}}$
     & $0.2590_{\pm0.0005}^{{\color{red!75!black} +9.3\%}}$ & $0.0504_{\pm0.0009}^{{\color{green!80!black} -86.0\%}}$ & $0.0705_{\pm0.0003}^{{\color{red!75!black} +11.6\%}}$ & $0.0077_{\pm0.0001}^{{\color{green!80!black} -84.6\%}}$ \\
    MiLoRA + ZS
     & $2.3007_{\pm0.0071}^{{\color{red!75!black} +6.4\%}}$ & $0.0031_{\pm0.0001}^{{\color{green!80!black} -92.9\%}}$ & $0.0577_{\pm0.0001}^{{\color{red!75!black} +8.5\%}}$ & $0.0008_{\pm0.0000}^{{\color{green!80!black} -94.6\%}}$
     & $0.2575_{\pm0.0004}^{{\color{red!75!black} +8.4\%}}$ & $0.2100_{\pm0.0022}^{{\color{green!80!black} -58.2\%}}$ & $0.0697_{\pm0.0003}^{{\color{red!75!black} +10.5\%}}$ & $0.0304_{\pm0.0003}^{{\color{green!80!black} -55.8\%}}$ \\
    PiSSA + EFS
     & $2.1119_{\pm0.0063}^{{\color{red!75!black} +1.5\%}}$ & $0.1319_{\pm0.0047}^{{\color{green!80!black} -33.4\%}}$ & $0.0512_{\pm0.0002}^{{\color{red!75!black} +1.6\%}}$ & $0.0597_{\pm0.0021}^{{\color{green!80!black} -34.2\%}}$
     & $0.2315_{\pm0.0004}^{{\color{red!75!black} +1.3\%}}$ & $0.5776_{\pm0.0323}^{{\color{red!75!black} +14.6\%}}$ & $0.0612_{\pm0.0001}^{{\color{red!75!black} +1.2\%}}$ & $0.0782_{\pm0.0043}^{{\color{red!75!black} +14.8\%}}$ \\
    LL + EFS
     & $2.1831_{\pm0.0044}^{{\color{red!75!black} +1.2\%}}$ & $0.0207_{\pm0.0005}^{{\color{green!80!black} -49.9\%}}$ & $0.0538_{\pm0.0001}^{{\color{red!75!black} +1.7\%}}$ & $0.0080_{\pm0.0001}^{{\color{green!80!black} -55.6\%}}$
     & $0.2400_{\pm0.0003}^{{\color{red!75!black} +1.3\%}}$ & $0.3104_{\pm0.0062}^{{\color{green!80!black} -13.7\%}}$ & $0.0642_{\pm0.0003}^{{\color{red!75!black} +1.6\%}}$ & $0.0433_{\pm0.0009}^{{\color{green!80!black} -13.4\%}}$ \\
    MiLoRA + EFS
     & $2.1848_{\pm0.0024}^{{\color{red!75!black} +1.1\%}}$ & $0.0250_{\pm0.0009}^{{\color{green!80!black} -42.4\%}}$ & $0.0539_{\pm0.0001}^{{\color{red!75!black} +1.3\%}}$ & $0.0077_{\pm0.0003}^{{\color{green!80!black} -47.6\%}}$
     & $0.2405_{\pm0.0002}^{{\color{red!75!black} +1.3\%}}$ & $0.4319_{\pm0.0068}^{{\color{green!80!black} -14.0\%}}$ & $0.0642_{\pm0.0002}^{{\color{red!75!black} +1.7\%}}$ & $0.0596_{\pm0.0010}^{{\color{green!80!black} -13.4\%}}$ \\
    \bottomrule
    \end{tabular}
    \label{tab:mde}
\end{table*}

\subsection{Monocular Depth Estimation}
We evaluate our method on Monocular Depth Estimation, using DepthAnything \citep{depthanything} with DINOv2 ViT-L backbone \citep{oquab2023dinov2}. We fine-tune a DepthAnything model pre-trained for general relative depth to metric depth for indoor (NYU \citep{nyu}) and outdoor scenes (KITTI \citep{kitti}), using the DepthAnything training setups \citep{depthanything}. As in \citep{quercia2025enhancing}, we use two separate heads, and initialize the new head from scratch. We measure forgetting as the absolute difference between the RMSE and AbsRel losses computed before and after fine-tuning.
Results reported in Table~\ref{tab:mde} are generally in line with our previous observations, i.e., \textit{ZS} achieves the greatest reduction in forgetting with slightly larger performance reduction than \textit{EFS} for the target task. In this case, both methods lead to notable forgetting reduction, but at some performance cost for the target task, which for \textit{EFS} is about $1-2\%$. An exception is LSLoRA applied to PiSSA, which for KITTI $\rightarrow$ NYU fails to decrease forgetting. We attribute this to PiSSA directing most updates to the leading singular components, which can inadvertently increase forgetting. Overall, \textit{EFS} emerges as the safest initialization strategy, generally leading to less forgetting while only minorly affecting performance. We report comparisons with competitor methods in Table~\ref{tab:mde_details}, where it emerges that best trade-offs are achieved when using LSLoRA, and in particular \textit{EFS}.
%

\subsection{Semantic Segmentation}
We evaluate our method on semantic segmentation by fine-tuning an ImageNet-1K pre-trained ViT-B model on ADE20K \citep{zhou2017scene} and Cityscapes \citep{cordts2016cityscapes}. Results in Table~\ref{tab:semseg} are generally consistent with our previous observations: \textit{ZS} achieves the largest reduction in forgetting, at the cost of a slightly larger drop in target-task performance than \textit{EFS}. For ADE20K, and to a lesser extent for Cityscapes, the per-class metrics, i.e. mean Intersection over Union (mIoU) and mean Accuracy (mAcc), decrease considerably, whereas the overall Accuracy (aAcc) decreases only slightly. We hypothesize that this stems from a performance drop on long-tail classes, which the method cannot address without auxiliary losses; this effect is therefore expected, particularly for \textit{ZS}, where the suppression is stronger. Overall, \textit{EFS} again achieves the best trade-off between target-task performance and forgetting. Results of competing methods are included in Table~\ref{tab:semseg_details}, highlighting that LSLoRA achieves the best trade-offs, particularly when combined with \textit{EFS}.

\begin{table*}[tb]
    \setlength{\tabcolsep}{3pt}
    \centering
    \scriptsize
    \caption{Results when fine-tuning an ImageNet-1K pre-trained ViT-B model for semantic segmentation on ADE20K \citep{zhou2017scene} and Cityscapes \citep{cordts2016cityscapes}. We report overall Accuracy (aAcc), mean Intersection over Union (mIoU), mean Accuracy (mAcc), and Forgetting. Superscripts show average percentage \textcolor{green!80!black}{gains} and \textcolor{red!75!black}{losses} of our LSLoRA strategies \textit{ZS} and \textit{EFS} on top of baselines. We highlight $\textbf{best}$ and \underline{second best} results.}
    \begin{tabular}{l cccc cccc}
    \toprule
    & \multicolumn{4}{c}{ADE20K} & \multicolumn{4}{c}{Cityscapes} \\
    \cmidrule(lr){2-5} \cmidrule(lr){6-9}
    Method & aAcc\,$\!^{\scriptstyle \uparrow}$ & mIoU\,$\!^{\scriptstyle \uparrow}$ & mAcc\,$\!^{\scriptstyle \uparrow}$ & Forg\,$\!^{\scriptstyle \downarrow}$ & aAcc\,$\!^{\scriptstyle \uparrow}$ & mIoU\,$\!^{\scriptstyle \uparrow}$ & mAcc\,$\!^{\scriptstyle \uparrow}$ & Forg\,$\!^{\scriptstyle \downarrow}$ \\
    \midrule
    PiSSA & $76.97_{\pm0.18}$ & $34.78_{\pm0.46}$ & $48.81_{\pm0.74}$ & $17.20_{\pm0.36}$ & $94.24_{\pm0.07}$ & $69.06_{\pm0.45}$ & $79.12_{\pm0.33}$ & $11.03_{\pm0.64}$ \\
    LL & $78.58_{\pm0.17}$ & $38.78_{\pm0.28}$ & $53.18_{\pm0.74}$ & $8.60_{\pm0.23}$ & $94.38_{\pm0.20}$ & $70.16_{\pm0.22}$ & $80.46_{\pm0.17}$ & $5.70_{\pm0.12}$ \\
    MiLoRA & $\underline{78.66}_{\pm0.17}$ & $\underline{39.07}_{\pm0.37}$ & $\underline{53.48}_{\pm0.80}$ & $9.97_{\pm0.10}$ & $\underline{94.46}_{\pm0.24}$ & $\underline{70.19}_{\pm0.43}$ & $\underline{80.48}_{\pm0.10}$ & $7.03_{\pm0.13}$ \\
    \midrule
    PiSSA + ZS & $73.36_{\pm0.34}^{\textcolor{red!75!black}{-4.7\%}}$ & $27.19_{\pm0.41}^{\textcolor{red!75!black}{-21.8\%}}$ & $39.61_{\pm0.80}^{\textcolor{red!75!black}{-18.8\%}}$ & $15.65_{\pm0.44}^{\textcolor{green!80!black}{-9.0\%}}$ & $92.79_{\pm0.18}^{\textcolor{red!75!black}{-1.5\%}}$ & $61.21_{\pm0.21}^{\textcolor{red!75!black}{-11.4\%}}$ & $72.93_{\pm0.18}^{\textcolor{red!75!black}{-7.8\%}}$ & $7.42_{\pm0.22}^{\textcolor{green!80!black}{-32.7\%}}$ \\
    LL + ZS & $75.57_{\pm0.46}^{\textcolor{red!75!black}{-3.8\%}}$ & $32.94_{\pm0.47}^{\textcolor{red!75!black}{-15.1\%}}$ & $47.44_{\pm0.71}^{\textcolor{red!75!black}{-10.8\%}}$ & $\bm{0.43}_{\pm0.05}^{\textcolor{green!80!black}{-95.0\%}}$ & $92.26_{\pm0.46}^{\textcolor{red!75!black}{-2.2\%}}$ & $62.52_{\pm0.50}^{\textcolor{red!75!black}{-10.9\%}}$ & $74.61_{\pm0.65}^{\textcolor{red!75!black}{-7.3\%}}$ & $\bm{-0.00}_{\pm0.00}^{\textcolor{green!80!black}{-100.0\%}}$ \\
    MiLoRA + ZS & $75.92_{\pm0.36}^{\textcolor{red!75!black}{-3.5\%}}$ & $33.88_{\pm0.15}^{\textcolor{red!75!black}{-13.3\%}}$ & $48.45_{\pm0.76}^{\textcolor{red!75!black}{-9.4\%}}$ & $2.23_{\pm0.13}^{\textcolor{green!80!black}{-77.6\%}}$ & $91.84_{\pm0.79}^{\textcolor{red!75!black}{-2.8\%}}$ & $61.52_{\pm0.32}^{\textcolor{red!75!black}{-12.4\%}}$ & $74.32_{\pm0.23}^{\textcolor{red!75!black}{-7.7\%}}$ & $0.88_{\pm0.05}^{\textcolor{green!80!black}{-87.5\%}}$ \\
    PiSSA + EFS & $76.22_{\pm0.26}^{\textcolor{red!75!black}{-1.0\%}}$ & $33.21_{\pm0.39}^{\textcolor{red!75!black}{-4.5\%}}$ & $47.12_{\pm0.15}^{\textcolor{red!75!black}{-3.5\%}}$ & $13.38_{\pm0.22}^{\textcolor{green!80!black}{-22.2\%}}$ & $93.99_{\pm0.10}^{\textcolor{red!75!black}{-0.3\%}}$ & $67.73_{\pm0.12}^{\textcolor{red!75!black}{-1.9\%}}$ & $78.16_{\pm0.20}^{\textcolor{red!75!black}{-1.2\%}}$ & $7.08_{\pm0.22}^{\textcolor{green!80!black}{-35.8\%}}$ \\
    LL + EFS & $78.04_{\pm0.20}^{\textcolor{red!75!black}{-0.7\%}}$ & $37.66_{\pm0.08}^{\textcolor{red!75!black}{-2.9\%}}$ & $52.12_{\pm0.64}^{\textcolor{red!75!black}{-2.0\%}}$ & $\underline{1.68}_{\pm0.05}^{\textcolor{green!80!black}{-80.5\%}}$ & $94.08_{\pm0.23}^{\textcolor{red!75!black}{-0.3\%}}$ & $68.12_{\pm0.46}^{\textcolor{red!75!black}{-2.9\%}}$ & $79.03_{\pm0.25}^{\textcolor{red!75!black}{-1.8\%}}$ & $\underline{0.85}_{\pm0.10}^{\textcolor{green!80!black}{-85.1\%}}$ \\
    MiLoRA + EFS & $78.06_{\pm0.12}^{\textcolor{red!75!black}{-0.8\%}}$ & $37.82_{\pm0.23}^{\textcolor{red!75!black}{-3.2\%}}$ & $52.12_{\pm0.61}^{\textcolor{red!75!black}{-2.5\%}}$ & $2.40_{\pm0.12}^{\textcolor{green!80!black}{-75.9\%}}$ & $93.59_{\pm0.49}^{\textcolor{red!75!black}{-0.9\%}}$ & $67.27_{\pm0.83}^{\textcolor{red!75!black}{-4.2\%}}$ & $78.61_{\pm0.37}^{\textcolor{red!75!black}{-2.3\%}}$ & $1.20_{\pm0.00}^{\textcolor{green!80!black}{-82.9\%}}$ \\
    \bottomrule
    \end{tabular}
    \label{tab:semseg}
\end{table*}

\subsection{Video Segmentation}
We additionally evaluate our method on video segmentation using the DAVIS~\cite{davis_2017} and VIP~\cite{VIP} benchmarks. We adopt the KNN affinity-based label propagation formulation employed at test time by \cite{jabri2020walk, Wang_2026_CVPR}, but we backpropagate through it while fine-tuning DINOv3 ViT-B backbones with rank 128. The resulting segmentation loss serves as the sole training signal, following the matching-based segmentation strategy of VideoMatch \cite{videomatch2018}. As for image classification and semantic segmentation, we measure forgetting as the signed difference in ImageNet top-1 accuracy before and after fine-tuning. We report the results in Table~\ref{tab:vip_dinov3_vitb16_bapissa} where it emerges that our method consistently improves forgetting with some degradation in performance towards the main task when using \textit{ZS} and competitive performance when using \textit{EFS}. In Appendix~\ref{app:video_semseg}, we report results for other baselines.

\begin{table}[tb]
\setlength{\tabcolsep}{3pt}
\scriptsize
\centering
\caption{Results when fine-tuning a pre-trained DINOv3 ViT-B/16 model for video segmentation on DAVIS and VIP datasets with rank 128. We report  Jaccard and F-measure (J\&F, for DAVIS), mean Intersection over Union (mIoU, for VIP), and Forgetting. We report the mean $\pm$ std of 3 independent runs. Superscripts show average percentage \textcolor{green!80!black}{gains} and \textcolor{red!75!black}{losses} of our LSLoRA strategies \textit{ZS} and \textit{EFS} on top of baselines. We highlight $\textbf{best}$ and \underline{second best} results.}
\label{tab:vip_dinov3_vitb16_bapissa}
    \begin{tabular}{@{}l cc cc@{}}
    \toprule
     & \multicolumn{2}{c}{DAVIS}
     & \multicolumn{2}{c}{VIP} \\
    \cmidrule(lr){2-3}
    \cmidrule(lr){4-5}
    Method
     & \multicolumn{1}{c}{J\&F$\uparrow$} & \multicolumn{1}{c}{Forg$\downarrow$}
     & \multicolumn{1}{c}{mIoU$\uparrow$} & \multicolumn{1}{c}{Forg$\downarrow$} \\
    \midrule
    PiSSA
     & $73.87_{\pm0.06}$ & $0.522_{\pm0.058}$
     & $\mathbf{52.79}_{\pm0.15}$ & $3.453_{\pm0.047}$ \\
    LL
     & $\mathbf{73.97}_{\pm0.12}$ & $0.065_{\pm0.002}$
     & $\underline{52.36}_{\pm0.06}$ & $1.076_{\pm0.012}$ \\
    MiLoRA
     & $\underline{73.93}_{\pm0.12}$ & $0.109_{\pm0.003}$
     & $51.44_{\pm0.31}$ & $1.351_{\pm0.017}$ \\
    \midrule
    PiSSA + ZS
     & $73.63_{\pm0.21}^{\textcolor{red!75!black}{-0.3\%}}$ & $0.395_{\pm0.046}^{\textcolor{green!80!black}{-24.3\%}}$
     & $51.09_{\pm0.24}^{\textcolor{red!75!black}{-3.2\%}}$ & $3.031_{\pm0.027}^{\textcolor{green!80!black}{-12.2\%}}$ \\
    LL + ZS
     & $\underline{73.20}_{\pm0.10}^{\textcolor{red!75!black}{-1.0\%}}$ & $\underline{0.023}_{\pm0.008}^{\textcolor{green!80!black}{-64.6\%}}$
     & $50.54_{\pm0.05}^{\textcolor{red!75!black}{-3.5\%}}$ & $\underline{0.488}_{\pm0.019}^{\textcolor{green!80!black}{-54.6\%}}$ \\
    MiLoRA + ZS
     & $73.33_{\pm0.12}^{\textcolor{red!75!black}{-0.8\%}}$ & $\mathbf{0.002}_{\pm0.007}^{\textcolor{green!80!black}{-98.2\%}}$
     & $49.89_{\pm0.02}^{\textcolor{red!75!black}{-3.0\%}}$ & $0.702_{\pm0.014}^{\textcolor{green!80!black}{-48.0\%}}$ \\
    PiSSA + EFS
     & $73.90_{\pm0.10}^{\textcolor{green!80!black}{+0.0\%}}$ & $0.402_{\pm0.056}^{\textcolor{green!80!black}{-23.0\%}}$
     & $52.03_{\pm0.35}^{\textcolor{red!75!black}{-1.4\%}}$ & $2.570_{\pm0.012}^{\textcolor{green!80!black}{-25.6\%}}$ \\
    LL + EFS
     & $73.37_{\pm0.06}^{\textcolor{red!75!black}{-0.8\%}}$ & $0.042_{\pm0.013}^{\textcolor{green!80!black}{-35.4\%}}$
     & $51.48_{\pm0.10}^{\textcolor{red!75!black}{-1.7\%}}$ & $\mathbf{0.581}_{\pm0.006}^{\textcolor{green!80!black}{-46.0\%}}$ \\
    MiLoRA + EFS
     & $73.53_{\pm0.06}^{\textcolor{red!75!black}{-0.5\%}}$ & $0.048_{\pm0.017}^{\textcolor{green!80!black}{-56.0\%}}$
     & $50.85_{\pm0.04}^{\textcolor{red!75!black}{-1.1\%}}$ & $\underline{0.749}_{\pm0.013}^{\textcolor{green!80!black}{-43.2\%}}$ \\
    \bottomrule
    \end{tabular}
\end{table}

\subsection{Resource considerations}
Our method introduces only a modest additional resource burden compared with existing approaches. In particular, all considered baselines, including PiSSA, MiLoRA, and LL, already require computing the singular value decomposition (SVD) components $U$, $\Sigma$, and $V$.
The main difference lies in modest computational and memory overheads given by the additional matrices $U$ and $V$ and the suppression operations during training. At inference, the adapted weights and suppression matrices can be merged into the base model after training, so no additional storage is required at deployment.
Across our experiments, the computational and memory overheads are at most $1.6\times$ and $1.1\times$ for ViT-Base, and $1.8\times$ and $1.2\times$ for ViT-Large, respectively. These costs therefore constitute a minor practical limitation.



\section{Discussion and Conclusion}
\label{Sec:Discussion}

LoRA \citep{hu2021lora} has attracted substantial interest in effective fine-tuning of pre-trained machine learning models,  and has given rise to a family of follow-up methods. A recent study \citep{quercia2026least} showed that LoRA initialization at different principal-component ranges creates a clear performance-forgetting trade-off, with intermediate singular vectors often offering the best balance because tuning the leading singular vectors directly changes the main directions of the pre-trained model, while tuning the minor singular vectors (MiLoRA \citep{wang2024milora}) can still strongly affect them. Still, existing work fails to offer well-defined strategies to balance the trade-off.

To address this, we propose LSLoRA, a plug-and-play method for SVD-based LoRA that suppresses undesired changes to singular vectors expected to remain frozen, thereby reducing forgetting. LSLoRA mitigates spectral leakage induced by LoRA modules through two strategies: Zero Suppression (ZS), a hard scheme that blocks leakage from all but the fine-tuned singular vectors, and Expected Forgetting Suppression (EFS), a soft scheme that suppresses updates according to their expected forgetting.

Through component-level analysis and extensive experiments across Computer Vision tasks, LSLoRA reduces forgetting—often by over 60\%—while maintaining competitive target-task performance with minor computational and memory overhead, achieving superior performance-forgetting trade-offs than state-of-the-art methods.

We further analyze two mechanisms underlying LoRA-induced forgetting. First, early fine-tuning can back-propagate noise from the not-yet-aligned head, eroding useful structure in the pre-trained backbone; warming up the head already reduces forgetting. Second, spectral leakage drives forgetting: \textit{ZS} constrains updates to the selected spectral subspace and strongly mitigates forgetting, while \textit{EFS} selectively suppresses changes in singular vectors with high expected forgetting, achieving comparable forgetting reductions but systematically higher task performance. Overall, these results identify spectral leakage as a key forgetting mechanism and show that LSLoRA offers attractive forgetting--performance trade-offs.


\paragraph{Limitations:} While our work studies a variety of machine learning models and datasets, the empirical evidence is limited to computer vision tasks and does not consider, e.g.\ LLMs, where large-scale training and fine-tuning may raise additional challenges. Moreover, although LSLoRA introduces only modest computational and memory overheads during training, these costs constitute a minor practical limitation; since the adapted weights can be merged into the base model after training, no additional storage is required at deployment. Finally, we observe that applying LSLoRA to PiSSA may sometimes fail to decrease forgetting, as PiSSA directs most updates to the leading singular components, which can inadvertently increase forgetting.



\bibliography{main}
\bibliographystyle{plain}

\newpage
\appendix
\onecolumn
\begin{center}
\textbf{\Large Supplementary Material}
\end{center}

\section{Hardware details}
\label{sec:app_hardware} 
We run our classification experiments using 1 A100 with 40GB dedicated RAM. For MDE experiments we use 8 A100s with 40GB each. All experiments are run for up to 24h.

\section{Training details}
\label{sec:app_training}

\subsection{Image Classification}
\label{app:cls_details}
We conduct all image classification experiments using a simple training procedure for ViT-B (and DINOv2): rank $r=32$, scaling factor $\alpha=32$, AdamW optimizer (LR=$2\times10^{-5}$, weight decay=$0.01$), batch size 10, over 200 epochs. For LL \citep{quercia2026least} we use $s=512$ (66\%) for ViT-B experiments and $s=768$ (75\%) for DINOv2 experiments.

\subsection{Monocular Depth Estimation}
\label{app:mde_details}
We conduct Monocular Depth Estimation experiments using DepthAnything \citep{depthanything} pre-trained models and fine-tuning procedure. We transfer from an indoor scenes (NYU \citep{nyu}) pre-trained DepthAnything model to outdoor scenes (KITTI \citep{kitti}), and vice versa. We use separate decode heads for the tasks, and initialize the new one from scratch.

\subsection{Semantic Segmentation}
\label{app:semseg_details}
We evaluate our method on semantic segmentation by fine-tuning an ImageNet-1K pre-trained ViT-B model on ADE20K \citep{zhou2017scene} and Cityscapes \citep{cordts2016cityscapes}. We use the mmsegmentation framework and configurations \citep{mmseg2020}, training for 80000 steps with a total batch size of 16 on 4 gpus and image resolution of 512x512 for ADE20K, and for 40000 steps with a total batch size of 16 on 8 gpus and image resolution of 512x1024 for Cityscapes.

\subsection{Video Segmentation}
\label{app:vidseg_details}
For video segmentation, we adopt the KNN label-propagation evaluation of \cite{jabri2020walk, Wang_2026_CVPR} on DAVIS~\cite{davis_2017} and VIP~\cite{VIP}, but backpropagate through it during fine-tuning and use the segmentation loss as the sole training signal, following VideoMatch~\cite{videomatch2018}.

\clearpage
\newpage
\section{Expected Forgetting}
\label{app:expected_forgetting}

\begin{figure}[h]
    \centering
    \includegraphics[width=0.45\columnwidth]{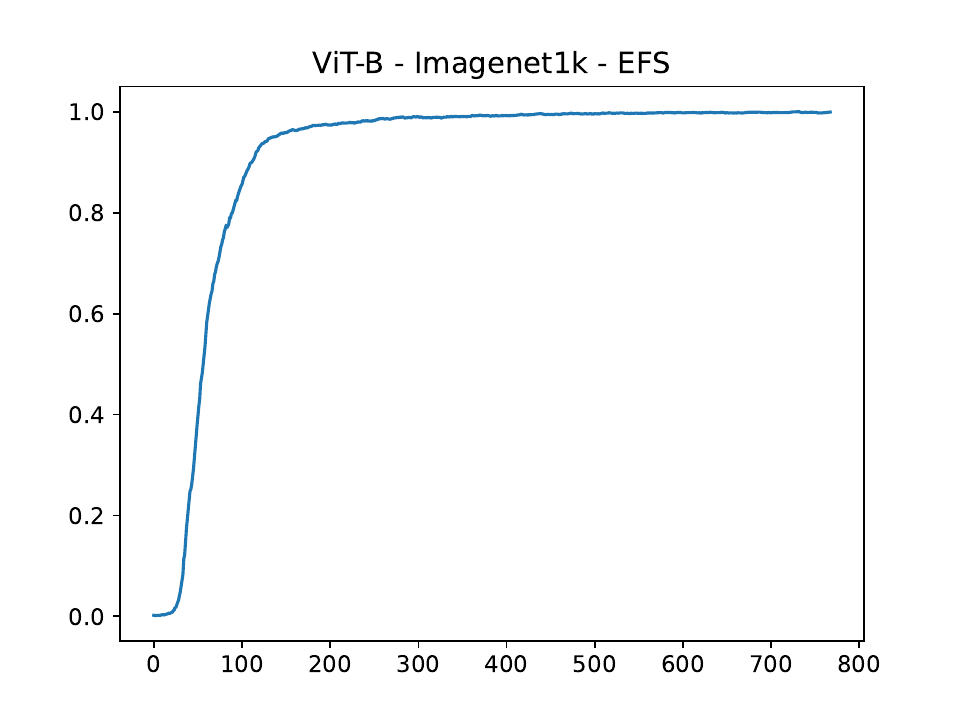}
    \includegraphics[width=0.45\columnwidth]{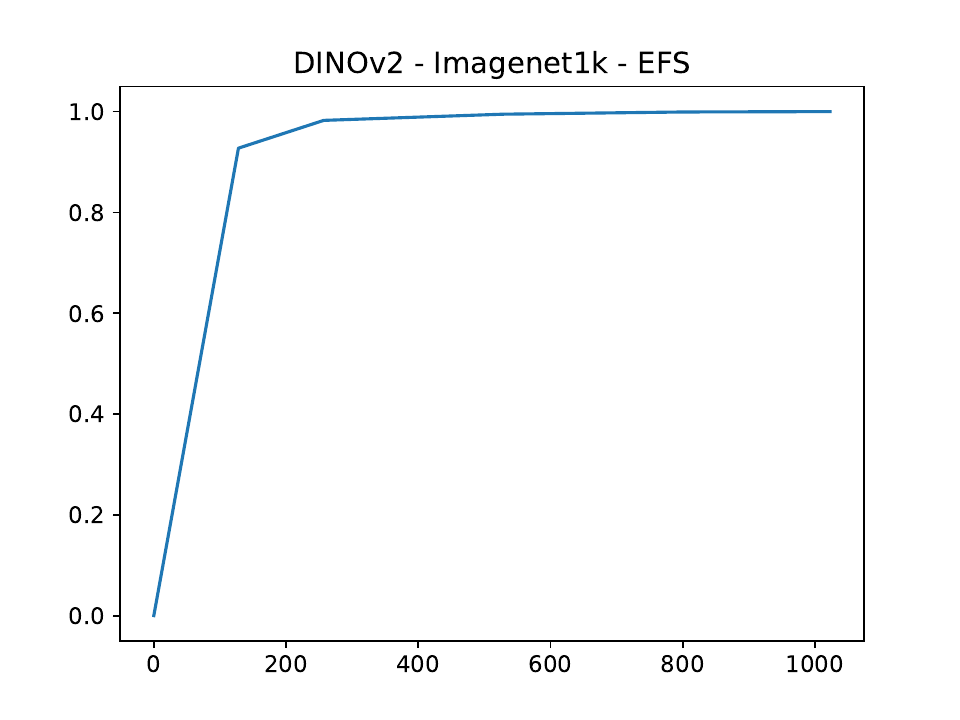}
    \includegraphics[width=0.45\columnwidth]{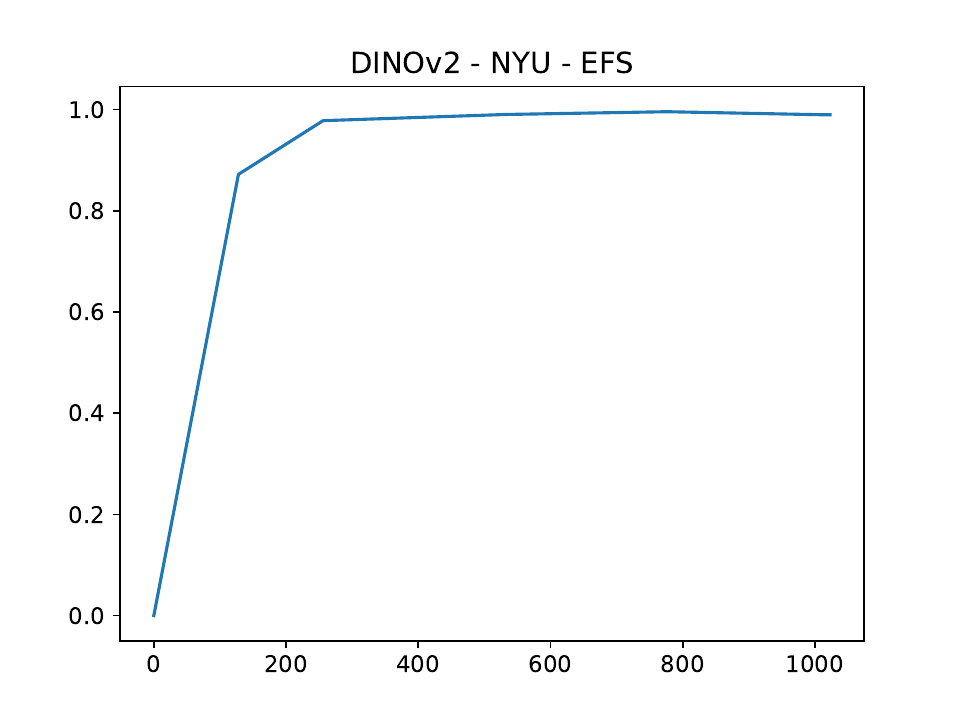}
    \includegraphics[width=0.45\columnwidth]{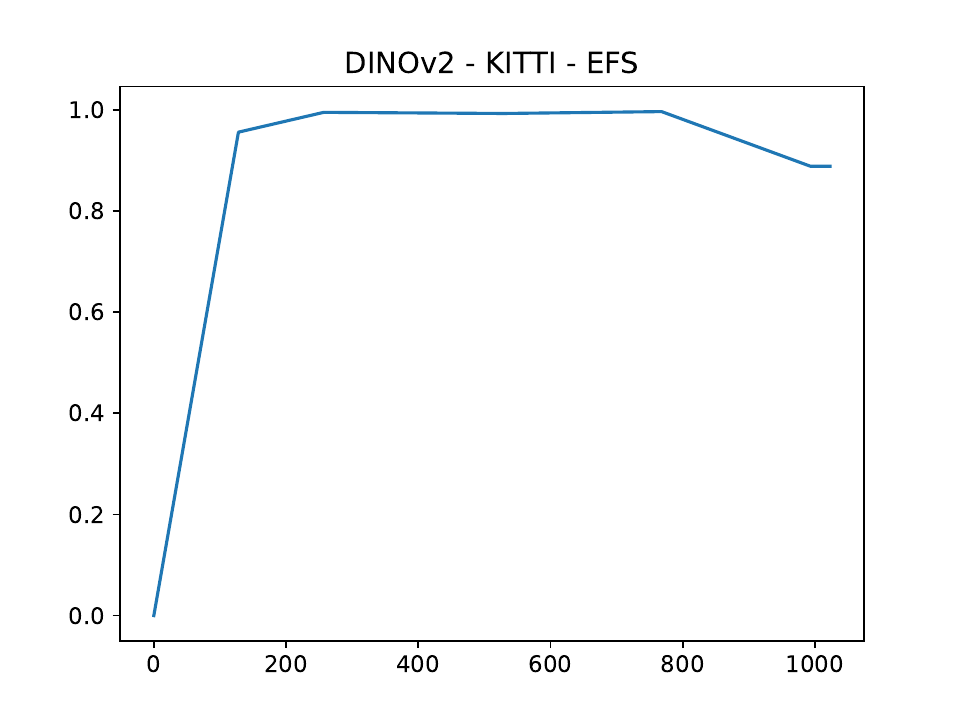}
    \caption{Expected Forgetting Suppression (EFS) of ImageNet1k pre-trained ViT-B (top left) and DINOv2 (top right), and NYU (bottom left) and KITTI (bottom right) pre-trained DepthAnything models.}
    \label{fig:ef}
\end{figure}

\clearpage
\newpage
\section{Image Classification}
In Table~\ref{tab:cls_all} we report the detailed results from Table~\ref{tab:cls} in the main paper, including standar deviations.

\label{sec:app_image_classification}
\begin{table*}[h]
    \setlength{\tabcolsep}{3pt} 
    \tiny
    \centering
    \caption{Accuracy and forgetting of an Imagenet1k pre-trained ViT-B fine-tuned to various classification datasets. Superscripts show average percentage \textcolor{green!80!black}{gains} and \textcolor{red!75!black}{losses} of our LSLoRA strategies \textit{ZS} and \textit{EFS} on top of baselines. We highlight $\textbf{best}$ and \underline{second best} results.}
    \begin{tabular}{ccccccc}
    \toprule
    Methods & \multicolumn{2}{c}{CIFAR10} & \multicolumn{2}{c}{CIFAR100} & \multicolumn{2}{c}{DTD} \\
    & Acc\,$\!^{\scriptstyle \uparrow}$ & Forg\,$\!^{\scriptstyle \downarrow}$ & Acc\,$\!^{\scriptstyle \uparrow}$ & Forg\,$\!^{\scriptstyle \downarrow}$ & Acc\,$\!^{\scriptstyle \uparrow}$ & Forg\,$\!^{\scriptstyle \downarrow}$ \\
    \midrule
    Full & $98.84_{\pm0.14}$ & $3.96_{\pm0.54}$ & $92.61_{\pm0.12}$ & $6.15_{\pm0.42}$ & $78.80_{\pm0.61}$ & $9.89_{\pm1.95}$ \\
    LoRA & $99.01_{\pm0.08}$ & $4.34_{\pm0.26}$ & $92.70_{\pm0.27}$ & $6.51_{\pm0.40}$ & $76.87_{\pm1.01}$ & $19.71_{\pm1.07}$ \\
    DoRA & $99.01_{\pm0.09}$ & $4.15_{\pm0.34}$ & $92.72_{\pm0.21}$ & $6.48_{\pm0.44}$ & $76.93_{\pm0.93}$ & $19.88_{\pm1.04}$ \\
    AdaLoRA & $\bm{99.07}_{\pm0.03}$ & $2.61_{\pm0.20}$ & $93.01_{\pm0.06}$ & $3.08_{\pm0.12}$ & $\bm{79.45}_{\pm0.21}$ & $3.28_{\pm0.29}$ \\
    OPLoRA & $98.97_{\pm0.04}$ & $2.37_{\pm0.15}$ & $92.91_{\pm0.10}$ & $2.92_{\pm0.11}$ & $78.48_{\pm0.47}$ & $7.14_{\pm1.12}$ \\
    KeepLoRA & $99.00_{\pm0.01}$ & $1.97_{\pm0.31}$ & $\bm{93.18}_{\pm0.11}$ & $2.03_{\pm0.30}$ & $74.14_{\pm1.32}$ & $17.88_{\pm12.60}$ \\
    \midrule
    PiSSA & $\underline{99.02}_{\pm0.08}$ & $5.45_{\pm0.41}$ & $93.04_{\pm0.11}$ & $8.23_{\pm0.30}$ & $77.46_{\pm0.23}$ & $11.03_{\pm1.12}$ \\
    LL  & $\underline{99.02}_{\pm0.06}$ & $1.71_{\pm0.18}$ & $93.08_{\pm0.05}$ & $2.54_{\pm0.15}$ & $78.72_{\pm0.31}$ & $5.63_{\pm0.53}$ \\
    MiLoRA & $99.00_{\pm0.07}$ & $2.14_{\pm0.08}$ & $92.95_{\pm0.08}$ & $3.39_{\pm0.16}$ & $78.40_{\pm0.55}$ & $6.20_{\pm0.37}$ \\
    \midrule
    PiSSA (+ZS) & $98.97_{\pm0.03}$ & $7.33_{\pm0.66}$ & $92.48_{\pm0.09}$ & $3.99_{\pm0.17}$ & $77.25_{\pm0.37}$ & $8.36_{\pm0.51}$ \\
    LL (+ZS) & $98.75_{\pm0.03}$ & $0.73_{\pm0.05}$ & $92.15_{\pm0.06}$ & $0.87_{\pm0.06}$ & $78.05_{\pm0.15}$ & $\bm{0.93}_{\pm0.13}$ \\
    MiLoRA (+ZS) & $98.83_{\pm0.03}$ & $1.45_{\pm0.13}$ & $92.11_{\pm0.04}$ & $0.95_{\pm0.04}$ & $78.11_{\pm0.65}$ & $2.03_{\pm0.23}$ \\
    PiSSA (+EFS) & $98.99_{\pm0.05}$ & $5.28_{\pm0.34}$ & $93.07_{\pm0.13}$ & $5.99_{\pm0.13}$ & $77.66_{\pm0.90}$ & $7.95_{\pm0.90}$ \\
    LL (+EFS) & $98.97_{\pm0.04}$ & $\underline{0.35}_{\pm0.10}$ & $\underline{93.15}_{\pm0.06}$ & $\bm{0.25}_{\pm0.05}$ & $78.87_{\pm0.45}$ & $\underline{1.33}_{\pm0.22}$ \\
    MiLoRA (+EFS) & $98.95_{\pm0.03}$ & $\bm{0.25}_{\pm0.02}$ & $92.93_{\pm0.09}$ & $\underline{0.44}_{\pm0.07}$ & $\underline{79.08}_{\pm0.51}$ & $3.16_{\pm0.52}$ \\
    \bottomrule
    \end{tabular}
    
    \begin{tabular}{ccccccc}
    \toprule
    Methods & \multicolumn{2}{c}{Caltech101} & \multicolumn{2}{c}{Caltech256} & \multicolumn{2}{c}{Food101} \\
     & Acc\,$\!^{\scriptstyle \uparrow}$ & Forg\,$\!^{\scriptstyle \downarrow}$ & Acc\,$\!^{\scriptstyle \uparrow}$ & Forg\,$\!^{\scriptstyle \downarrow}$ & Acc\,$\!^{\scriptstyle \uparrow}$ & Forg\,$\!^{\scriptstyle \downarrow}$ \\
    \midrule
    Full & $91.61_{\pm0.99}$ & $11.71_{\pm0.74}$ & $93.56_{\pm0.18}$ & $14.18_{\pm1.09}$ & $89.76_{\pm0.16}$ & $4.98_{\pm0.23}$ \\
    LoRA & $92.07_{\pm0.42}$ & $15.62_{\pm0.71}$ & $93.94_{\pm0.13}$ & $11.58_{\pm0.23}$ & $89.98_{\pm0.04}$ & $6.51_{\pm0.59}$ \\
    DoRA & $\underline{92.14}_{\pm0.47}$ & $15.64_{\pm0.69}$ & $93.94_{\pm0.15}$ & $11.63_{\pm0.16}$ & $89.99_{\pm0.10}$ & $6.67_{\pm0.64}$ \\
    AdaLoRA & $91.41_{\pm0.22}$ & $1.66_{\pm0.14}$ & $\underline{94.60}_{\pm0.24}$ & $2.70_{\pm0.04}$ & $\bm{90.19}_{\pm0.01}$ & $2.48_{\pm0.21}$ \\
    OPLoRA & $91.86_{\pm0.54}$ & $4.10_{\pm0.19}$ & $94.10_{\pm0.14}$ & $4.05_{\pm0.30}$ & $89.84_{\pm0.13}$ & $3.01_{\pm0.06}$ \\
    KeepLoRA & $\bm{92.18}_{\pm0.57}$ & $3.37_{\pm0.36}$ & $94.24_{\pm0.32}$ & $2.56_{\pm0.55}$ & $\underline{90.18}_{\pm0.06}$ & $1.41_{\pm0.07}$ \\
    \midrule
    PiSSA & $91.74_{\pm1.13}$ & $7.24_{\pm0.28}$ & $93.87_{\pm0.43}$ & $8.46_{\pm0.55}$ & $89.75_{\pm0.10}$ & $7.01_{\pm0.20}$ \\
    LL  & $91.57_{\pm0.67}$ & $3.48_{\pm0.16}$ & $94.52_{\pm0.25}$ & $4.78_{\pm0.28}$ & $90.05_{\pm0.14}$ & $2.75_{\pm0.19}$ \\
    MiLoRA & $91.83_{\pm0.29}$ & $5.81_{\pm0.45}$ & $94.47_{\pm0.12}$ & $6.43_{\pm0.49}$ & $90.07_{\pm0.09}$ & $3.40_{\pm0.07}$ \\
    \midrule
    PiSSA (+ZS) & $91.69_{\pm0.39}$ & $3.37_{\pm0.05}$ & $94.32_{\pm0.07}$ & $1.71_{\pm0.13}$ & $89.33_{\pm0.11}$ & $4.23_{\pm0.11}$ \\
    LL (+ZS) & $91.45_{\pm0.10}$ & $\bm{0.03}_{\pm0.04}$ & $94.36_{\pm0.21}$ & $\underline{0.08}_{\pm0.06}$ & $88.95_{\pm0.06}$ & $\underline{0.49}_{\pm0.04}$ \\
    MiLoRA (+ZS) & $91.40_{\pm0.06}$ & $\underline{0.25}_{\pm0.05}$ & $94.13_{\pm0.19}$ & $\bm{-0.16}_{\pm0.05}$ & $88.91_{\pm0.06}$ & $\bm{0.37}_{\pm0.05}$ \\
    PiSSA (+EFS) & $91.99_{\pm0.96}$ & $5.50_{\pm0.24}$ & $94.16_{\pm0.20}$ & $6.28_{\pm0.37}$ & $89.74_{\pm0.06}$ & $4.86_{\pm0.07}$ \\
    LL (+EFS) & $91.90_{\pm0.27}$ & $1.08_{\pm0.15}$ & $\bm{94.76}_{\pm0.20}$ & $1.99_{\pm0.18}$ & $\underline{90.18}_{\pm0.04}$ & $0.68_{\pm0.08}$ \\
    MiLoRA (+EFS) & $92.06_{\pm0.39}$ & $2.06_{\pm0.16}$ & $94.49_{\pm0.20}$ & $2.18_{\pm0.08}$ & $90.12_{\pm0.07}$ & $0.64_{\pm0.03}$ \\
    \bottomrule
    \end{tabular}
    
    \begin{tabular}{ccccccc}
    \toprule
    Methods & \multicolumn{2}{c}{O. Pets} & \multicolumn{2}{c}{O. Flowers} & \multicolumn{2}{c}{S. Cars} \\
     & Acc\,$\!^{\scriptstyle \uparrow}$ & Forg\,$\!^{\scriptstyle \downarrow}$ & Acc\,$\!^{\scriptstyle \uparrow}$ & Forg\,$\!^{\scriptstyle \downarrow}$ & Acc\,$\!^{\scriptstyle \uparrow}$ & Forg\,$\!^{\scriptstyle \downarrow}$ \\
    \midrule
    Full & $92.93_{\pm0.25}$ & $5.30_{\pm0.59}$ & $98.38_{\pm0.25}$ & $3.49_{\pm0.31}$ & $\bm{83.51}_{\pm0.48}$ & $8.82_{\pm0.47}$ \\
    LoRA & $92.95_{\pm0.31}$ & $6.62_{\pm0.37}$ & $98.76_{\pm0.25}$ & $4.49_{\pm0.57}$ & $80.77_{\pm0.49}$ & $12.13_{\pm0.46}$ \\
    DoRA & $92.98_{\pm0.18}$ & $6.56_{\pm0.37}$ & $98.77_{\pm0.27}$ & $4.52_{\pm0.57}$ & $80.87_{\pm0.44}$ & $12.28_{\pm0.34}$ \\
    AdaLoRA & $\bm{93.83}_{\pm0.13}$ & $0.58_{\pm0.04}$ & $99.14_{\pm0.05}$ & $\bm{-0.36}_{\pm0.04}$ & $78.80_{\pm0.18}$ & $2.85_{\pm0.17}$ \\
    OPLoRA & $93.44_{\pm0.15}$ & $3.25_{\pm0.20}$ & $99.11_{\pm0.12}$ & $1.45_{\pm0.18}$ & $81.64_{\pm0.25}$ & $4.81_{\pm0.37}$ \\
    KeepLoRA & $93.40_{\pm0.22}$ & $3.04_{\pm0.56}$ & $98.08_{\pm0.87}$ & $2.93_{\pm1.75}$ & $81.87_{\pm0.40}$ & $7.86_{\pm1.13}$ \\
    \midrule
    PiSSA & $93.28_{\pm0.18}$ & $4.55_{\pm0.23}$ & $99.00_{\pm0.11}$ & $2.25_{\pm0.56}$ & $81.83_{\pm0.59}$ & $9.55_{\pm0.36}$ \\
    LL  & $93.72_{\pm0.24}$ & $2.09_{\pm0.06}$ & $99.17_{\pm0.08}$ & $0.71_{\pm0.08}$ & $81.97_{\pm0.37}$ & $4.38_{\pm0.11}$ \\
    MiLoRA & $93.39_{\pm0.16}$ & $2.11_{\pm0.18}$ & $99.09_{\pm0.12}$ & $0.87_{\pm0.19}$ & $81.14_{\pm0.42}$ & $4.87_{\pm0.17}$ \\
    \midrule
    PiSSA (+ZS) & $93.40_{\pm0.20}$ & $2.88_{\pm0.22}$ & $99.13_{\pm0.17}$ & $1.08_{\pm0.17}$ & $77.65_{\pm0.45}$ & $8.90_{\pm0.34}$ \\
    LL (+ZS) & $93.71_{\pm0.20}$ & $\bm{0.08}_{\pm0.02}$ & $\underline{99.24}_{\pm0.04}$ & $-0.01_{\pm0.04}$ & $74.36_{\pm0.16}$ & $\underline{1.50}_{\pm0.09}$ \\
    MiLoRA (+ZS) & $93.40_{\pm0.11}$ & $\underline{0.41}_{\pm0.05}$ & $99.18_{\pm0.04}$ & $0.04_{\pm0.08}$ & $73.39_{\pm0.34}$ & $1.80_{\pm0.06}$ \\
    PiSSA (+EFS) & $93.18_{\pm0.13}$ & $3.53_{\pm0.19}$ & $99.05_{\pm0.13}$ & $1.03_{\pm0.18}$ & $82.05_{\pm0.31}$ & $6.23_{\pm0.26}$ \\
    LL (+EFS) & $\underline{93.79}_{\pm0.25}$ & $0.56_{\pm0.01}$ & $\bm{99.33}_{\pm0.02}$ & $\underline{-0.05}_{\pm0.05}$ & $\underline{82.08}_{\pm0.36}$ & $\bm{1.42}_{\pm0.05}$ \\
    MiLoRA (+EFS) & $93.50_{\pm0.20}$ & $1.15_{\pm0.06}$ & $99.22_{\pm0.06}$ & $0.13_{\pm0.06}$ & $81.42_{\pm0.26}$ & $1.64_{\pm0.15}$ \\
    \bottomrule
    \end{tabular}
    
    \begin{tabular}{ccccc|cc}
    \toprule
    Methods & \multicolumn{2}{c}{S. Dogs} & \multicolumn{2}{c}{FGVC Aircraft} & \multicolumn{2}{c}{Average} \\
     & Acc\,$\!^{\scriptstyle \uparrow}$ & Forg\,$\!^{\scriptstyle \downarrow}$ & Acc\,$\!^{\scriptstyle \uparrow}$ & Forg\,$\!^{\scriptstyle \downarrow}$ & Acc\,$\!^{\scriptstyle \uparrow}$ & Forg\,$\!^{\scriptstyle \downarrow}$ \\
    \midrule
    Full & $87.58_{\pm0.21}$ & $2.69_{\pm0.13}$ & $\bm{73.93}_{\pm0.46}$ & $6.34_{\pm0.80}$ & $89.23_{\pm0.35}$ & $7.05_{\pm0.66}$ \\
    LoRA & $90.08_{\pm0.29}$ & $0.43_{\pm0.11}$ & $66.89_{\pm0.72}$ & $8.70_{\pm0.89}$ & $88.55_{\pm0.36}$ & $8.79_{\pm0.51}$ \\
    DoRA & $90.06_{\pm0.34}$ & $0.44_{\pm0.08}$ & $67.29_{\pm0.96}$ & $8.73_{\pm0.93}$ & $88.61_{\pm0.38}$ & $8.82_{\pm0.51}$ \\
    AdaLoRA & $\bm{91.52}_{\pm0.21}$ & $\bm{-0.44}_{\pm0.03}$ & $63.53_{\pm0.56}$ & $0.79_{\pm0.07}$ & $88.60_{\pm0.17}$ & $1.75_{\pm0.12}$ \\
    OPLoRA & $89.90_{\pm0.25}$ & $0.79_{\pm0.17}$ & $69.25_{\pm1.55}$ & $3.73_{\pm0.32}$ & $89.05_{\pm0.34}$ & $3.42_{\pm0.29}$ \\
    KeepLoRA & $90.34_{\pm0.17}$ & $0.55_{\pm0.18}$ & $69.73_{\pm1.38}$ & $6.41_{\pm1.15}$ & $88.76_{\pm0.49}$ & $4.55_{\pm1.72}$ \\
    \midrule
    PiSSA & $89.93_{\pm0.18}$ & $0.81_{\pm0.18}$ & $\underline{71.00}_{\pm0.89}$ & $6.41_{\pm0.48}$ & $89.08_{\pm0.37}$ & $6.45_{\pm0.42}$ \\
    LL & $90.73_{\pm0.08}$ & $-0.02_{\pm0.08}$ & $69.68_{\pm0.84}$ & $2.92_{\pm0.32}$ & $\underline{89.29}_{\pm0.28}$ & $2.82_{\pm0.19}$ \\
    MiLoRA & $90.67_{\pm0.14}$ & $-0.09_{\pm0.11}$ & $68.50_{\pm0.59}$ & $3.35_{\pm0.26}$ & $89.05_{\pm0.24}$ & $3.50_{\pm0.23}$ \\
    \midrule
    PiSSA (+ZS) & $91.09_{\pm0.07}$ & $0.49_{\pm0.11}$ & $65.57_{\pm0.67}$ & $6.86_{\pm0.19}$ & $88.26_{\pm0.24}^{{\color{red!75!black} -1\%}}$ & $4.47_{\pm0.24}^{{\color{green!80!black} -31\%}}$ \\
    LL (+ZS) & $91.44_{\pm0.03}$ & $-0.20_{\pm0.06}$ & $60.30_{\pm0.71}$ & $\bm{0.63}_{\pm0.09}$ & $87.52_{\pm0.16}^{{\color{red!75!black} -2\%}}$ & $\bm{0.47}_{\pm0.06}^{{\color{green!80!black} -83\%}}$ \\
    MiLoRA (+ZS) & $\underline{91.51}_{\pm0.09}$ & $\underline{-0.26}_{\pm0.02}$ & $59.52_{\pm1.15}$ & $0.90_{\pm0.02}$ & $87.32_{\pm0.25}^{{\color{red!75!black} -1.9\%}}$ & $\underline{0.71}_{\pm0.07}^{{\color{green!80!black} -80\%}}$ \\
    PiSSA (+EFS) & $89.99_{\pm0.19}$ & $0.46_{\pm0.07}$ & $70.48_{\pm1.25}$ & $4.27_{\pm0.17}$ & $89.12_{\pm0.39}^{{\color{green!80!black} +0.1\%}}$ & $4.67_{\pm0.27}^{{\color{green!80!black} -28\%}}$ \\
    LL (+EFS) & $90.89_{\pm0.07}$ & $-0.03_{\pm0.08}$ & $69.40_{\pm0.56}$ & $\underline{0.77}_{\pm0.14}$ & $\bm{89.39}_{\pm0.21}^{{\color{green!80!black} +0.1\%}}$ & $0.76_{\pm0.10}^{{\color{green!80!black} -73\%}}$ \\
    MiLoRA (+EFS) & $90.89_{\pm0.07}$ & $-0.01_{\pm0.10}$ & $68.38_{\pm1.06}$ & $0.97_{\pm0.13}$ & $89.19_{\pm0.27}^{{\color{green!80!black} +0.2\%}}$ & $1.15_{\pm0.13}^{{\color{green!80!black} -67\%}}$ \\
    \bottomrule
    \end{tabular}
    \label{tab:cls_all}
\end{table*}

\clearpage
\newpage
\subsection{Pre-warming the classification head}
In Table~\ref{tab:cls_warmup} we report the image classification results when warmin up the new classification head for 10 epochs, before fine-tuning for 200 epochs. We do this to avoid the random initialization of the new head to backpropagate noise into the pre-trained model. Results show that forgetting is already reduced with respect to not warming up the head, but applying our proposed method with its \textit{ZS} and \textit{EFS} initializations brings additional benefits and reduces forgetting as claimed in the main paper.

\begin{table*}[h]
    \setlength{\tabcolsep}{2pt} 
    \scriptsize
    \centering
    \caption{Pre-warmed head. Accuracy and forgetting of an Imagenet1k pre-trained ViT-B fine-tuned to various classification datasets.We fine-tune only the head for 10 epochs, then the entire model for 200 epochs. Superscripts show average percentage \textcolor{green!80!black}{gains} and \textcolor{red!75!black}{losses} of our LSLoRA strategies \textit{ZS} and \textit{EFS} on top of baselines. We highlight $\textbf{best}$ and \underline{second best} results.}

    \begin{tabular}{ccccccc}
    \toprule
    Methods & \multicolumn{2}{c}{cifar10} & \multicolumn{2}{c}{cifar100} & \multicolumn{2}{c}{dtd} \\
     & Acc & Forg & Acc & Forg & Acc & Forg \\
    \midrule
    PiSSA & $99.02_{\pm0.05}$ & $3.36_{\pm0.12}$ & $93.20_{\pm0.06}$ & $5.45_{\pm0.10}$ & $78.66_{\pm0.63}$ & $6.51_{\pm0.97}$ \\
    LL & $\bm{99.03}_{\pm0.07}$ & $1.09_{\pm0.06}$ & $\underline{93.31}_{\pm0.07}$ & $1.26_{\pm0.08}$ & $78.95_{\pm0.58}$ & $2.02_{\pm0.23}$ \\
    MiLoRA & $99.01_{\pm0.03}$ & $0.41_{\pm0.09}$ & $93.20_{\pm0.12}$ & $1.74_{\pm0.11}$ & $\underline{79.31}_{\pm0.38}$ & $5.78_{\pm0.49}$ \\
    \midrule
    PiSSA + ZS & $98.94_{\pm0.03}$ & $2.91_{\pm0.06}$ & $92.62_{\pm0.14}$ & $2.68_{\pm0.06}$ & $77.78_{\pm0.58}$ & $6.12_{\pm0.43}$ \\
    LL + ZS & $98.74_{\pm0.04}$ & $0.46_{\pm0.02}$ & $92.25_{\pm0.10}$ & $0.53_{\pm0.03}$ & $77.90_{\pm0.25}$ & $\bm{0.67}_{\pm0.09}$ \\
    MiLoRA + ZS & $98.86_{\pm0.02}$ & $0.72_{\pm0.07}$ & $92.15_{\pm0.07}$ & $0.49_{\pm0.05}$ & $78.35_{\pm0.24}$ & $1.64_{\pm0.23}$ \\
    PiSSA + EFS & $\bm{99.03}_{\pm0.02}$ & $2.25_{\pm0.08}$ & $93.21_{\pm0.09}$ & $4.01_{\pm0.08}$ & $78.09_{\pm0.13}$ & $5.09_{\pm0.86}$ \\
    LL + EFS & $99.00_{\pm0.02}$ & $\underline{0.13}_{\pm0.01}$ & $93.29_{\pm0.07}$ & $\bm{-0.04}_{\pm0.02}$ & $79.07_{\pm0.35}$ & $\underline{0.78}_{\pm0.05}$ \\
    MiLoRA + EFS & $\bm{99.03}_{\pm0.06}$ & $\bm{-0.03}_{\pm0.04}$ & $\bm{93.33}_{\pm0.07}$ & $\underline{0.01}_{\pm0.03}$ & $\bm{79.32}_{\pm0.39}$ & $1.99_{\pm0.19}$ \\
    \bottomrule
    \end{tabular}
    
    \begin{tabular}{ccccccc}
    \toprule
    Methods & \multicolumn{2}{c}{caltech101} & \multicolumn{2}{c}{caltech256} & \multicolumn{2}{c}{food101} \\
     & Acc & Forg & Acc & Forg & Acc & Forg \\
    \midrule
    PiSSA & $\bm{92.91}_{\pm0.73}$ & $5.29_{\pm0.30}$ & $94.33_{\pm0.06}$ & $1.10_{\pm0.09}$ & $90.06_{\pm0.18}$ & $0.62_{\pm0.17}$ \\
    LL & $92.26_{\pm0.57}$ & $2.87_{\pm0.24}$ & $94.72_{\pm0.20}$ & $0.95_{\pm0.11}$ & $90.07_{\pm0.03}$ & $1.21_{\pm0.03}$ \\
    MiLoRA & $92.48_{\pm0.47}$ & $4.12_{\pm0.41}$ & $94.68_{\pm0.31}$ & $1.81_{\pm0.11}$ & $90.22_{\pm0.05}$ & $1.63_{\pm0.18}$ \\
    \midrule
    PiSSA + ZS & $92.11_{\pm0.34}$ & $2.52_{\pm0.09}$ & $94.36_{\pm0.17}$ & $0.66_{\pm0.08}$ & $89.61_{\pm0.06}$ & $2.80_{\pm0.04}$ \\
    LL + ZS & $91.47_{\pm0.13}$ & $\bm{-0.07}_{\pm0.02}$ & $94.42_{\pm0.07}$ & $\underline{-0.17}_{\pm0.06}$ & $89.20_{\pm0.06}$ & $0.15_{\pm0.08}$ \\
    MiLoRA + ZS & $91.56_{\pm0.13}$ & $\underline{0.05}_{\pm0.07}$ & $94.18_{\pm0.25}$ & $\bm{-0.61}_{\pm0.07}$ & $89.13_{\pm0.09}$ & $\bm{0.02}_{\pm0.02}$ \\
    PiSSA + EFS & $92.56_{\pm0.62}$ & $4.32_{\pm0.39}$ & $94.21_{\pm0.30}$ & $2.73_{\pm0.13}$ & $89.97_{\pm0.11}$ & $0.17_{\pm0.04}$ \\
    LL + EFS & $92.37_{\pm0.62}$ & $0.66_{\pm0.14}$ & $\underline{94.81}_{\pm0.20}$ & $-0.06_{\pm0.04}$ & $\underline{90.26}_{\pm0.03}$ & $0.19_{\pm0.07}$ \\
    MiLoRA + EFS & $\underline{92.64}_{\pm0.63}$ & $1.45_{\pm0.09}$ & $\bm{94.85}_{\pm0.13}$ & $0.88_{\pm0.04}$ & $\bm{90.31}_{\pm0.07}$ & $\underline{0.05}_{\pm0.05}$ \\
    \bottomrule
    \end{tabular}
    
    \begin{tabular}{ccccccc}
    \toprule
    Methods & \multicolumn{2}{c}{o3tpet} & \multicolumn{2}{c}{oflowers102} & \multicolumn{2}{c}{scars} \\
     & Acc & Forg & Acc & Forg & Acc & Forg \\
    \midrule
    PiSSA & $93.69_{\pm0.15}$ & $0.66_{\pm0.14}$ & $99.14_{\pm0.07}$ & $1.41_{\pm0.17}$ & $\underline{82.70}_{\pm0.52}$ & $7.79_{\pm0.18}$ \\
    LL & $93.96_{\pm0.09}$ & $0.85_{\pm0.02}$ & $\underline{99.28}_{\pm0.09}$ & $0.19_{\pm0.04}$ & $82.68_{\pm0.23}$ & $3.59_{\pm0.10}$ \\
    MiLoRA & $93.83_{\pm0.13}$ & $0.76_{\pm0.11}$ & $99.19_{\pm0.05}$ & $0.18_{\pm0.12}$ & $82.40_{\pm0.44}$ & $4.16_{\pm0.07}$ \\
    \midrule
    PiSSA + ZS & $93.74_{\pm0.14}$ & $1.68_{\pm0.10}$ & $99.19_{\pm0.10}$ & $0.67_{\pm0.10}$ & $78.07_{\pm0.44}$ & $7.50_{\pm0.31}$ \\
    LL + ZS & $\underline{93.98}_{\pm0.05}$ & $\bm{-0.12}_{\pm0.03}$ & $99.27_{\pm0.04}$ & $\underline{-0.09}_{\pm0.04}$ & $74.31_{\pm0.34}$ & $\bm{1.27}_{\pm0.03}$ \\
    MiLoRA + ZS & $93.45_{\pm0.16}$ & $\underline{0.06}_{\pm0.04}$ & $99.23_{\pm0.03}$ & $-0.05_{\pm0.06}$ & $73.57_{\pm0.10}$ & $1.57_{\pm0.04}$ \\
    PiSSA + EFS & $93.68_{\pm0.04}$ & $0.28_{\pm0.06}$ & $99.17_{\pm0.04}$ & $0.65_{\pm0.11}$ & $\bm{82.75}_{\pm0.57}$ & $5.28_{\pm0.12}$ \\
    LL + EFS & $\bm{94.08}_{\pm0.10}$ & $0.17_{\pm0.06}$ & $\bm{99.32}_{\pm0.05}$ & $\bm{-0.15}_{\pm0.08}$ & $82.31_{\pm0.28}$ & $\bm{1.27}_{\pm0.05}$ \\
    MiLoRA + EFS & $93.87_{\pm0.19}$ & $0.57_{\pm0.07}$ & $99.25_{\pm0.05}$ & $-0.06_{\pm0.08}$ & $82.35_{\pm0.39}$ & $1.46_{\pm0.03}$ \\
    \bottomrule
    \end{tabular}
    
    \begin{tabular}{ccccc|cc}
    \toprule
    Methods & \multicolumn{2}{c}{sdogs} & \multicolumn{2}{c}{aircraft} & \multicolumn{2}{c}{Average} \\
     & Acc & Forg & Acc & Forg & Acc & Forg \\
    \midrule
    PiSSA & $91.07_{\pm0.23}$ & $0.06_{\pm0.08}$ & $\underline{70.93}_{\pm0.46}$ & $4.92_{\pm0.33}$ & $\bm{89.61}_{\pm0.29}$ & $3.38_{\pm0.24}$ \\
    LL & $\underline{91.64}_{\pm0.19}$ & $-0.37_{\pm0.05}$ & $69.58_{\pm0.48}$ & $2.31_{\pm0.09}$ & $89.59_{\pm0.24}$ & $1.45_{\pm0.10}$ \\
    MiLoRA & $91.59_{\pm0.12}$ & $\bm{-0.42}_{\pm0.02}$ & $69.25_{\pm0.43}$ & $2.64_{\pm0.17}$ & $89.56_{\pm0.23}$ & $2.07_{\pm0.17}$ \\
    \midrule
    PiSSA + ZS & $91.61_{\pm0.14}$ & $-0.22_{\pm0.07}$ & $65.59_{\pm0.65}$ & $5.97_{\pm0.18}$ & $88.51_{\pm0.25}^{{\color{red!75!black} -1.2\%}}$ & $3.03_{\pm0.14}^{{\color{green!80!black} -10\%}}$ \\
    LL + ZS & $91.61_{\pm0.03}$ & $-0.25_{\pm0.02}$ & $59.98_{\pm1.00}$ & $\bm{0.47}_{\pm0.07}$ & $87.56_{\pm0.19}^{{\color{red!75!black} -2.3\%}}$ & $\bm{0.26}_{\pm0.04}^{{\color{green!80!black} -82\%}}$ \\
    MiLoRA + ZS & $\bm{91.67}_{\pm0.11}$ & $\underline{-0.40}_{\pm0.04}$ & $59.21_{\pm0.48}$ & $0.78_{\pm0.10}$ & $87.40_{\pm0.15}^{{\color{red!75!black} -2.4\%}}$ & $0.39_{\pm0.07}^{{\color{green!80!black} -81\%}}$ \\
    PiSSA + EFS & $91.16_{\pm0.24}$ & $-0.09_{\pm0.09}$ & $\bm{71.16}_{\pm0.25}$ & $3.52_{\pm0.28}$ & $89.54_{\pm0.22}^{{\color{red!75!black} -0.1\%}}$ & $2.56_{\pm0.20}^{{\color{green!80!black} -24\%}}$ \\
    LL + EFS & $91.58_{\pm0.18}$ & $-0.38_{\pm0.03}$ & $69.57_{\pm0.23}$ & $\underline{0.56}_{\pm0.08}$ & $\bm{89.61}_{\pm0.19}^{{\color{green!80!black} +0.0\%}}$ & $\underline{0.28}_{\pm0.06}^{{\color{green!80!black} -81\%}}$ \\
    MiLoRA + EFS & $91.55_{\pm0.13}$ & $-0.38_{\pm0.02}$ & $69.13_{\pm0.84}$ & $0.67_{\pm0.12}$ & $89.60_{\pm0.27}^{{\color{green!80!black} +0.0\%}}$ & $0.60_{\pm0.07}^{{\color{green!80!black} -71\%}}$ \\
    \bottomrule
    \end{tabular}
    \label{tab:cls_warmup}
\end{table*}

\clearpage
\newpage
\subsection{Image Classification with DINOv2 ViT-L backbone}

In Table~\ref{tab:dinov2_cls_detail} we report the image classification results when fine-tuning a DINOv2 ViT-L backbone. Results further confirm that our proposed method with its \textit{ZS} and \textit{EFS} initializations reduces forgetting as claimed in the main paper.

\begin{table*}[h]
    \setlength{\tabcolsep}{3pt} 
    \scriptsize
    \centering
    \caption{Accuracy and forgetting of an Imagenet1k pre-trained ViT-B fine-tuned to various classification datasets. Superscripts show average percentage \textcolor{green!80!black}{gains} and \textcolor{red!75!black}{losses} of our LSLoRA strategies \textit{ZS} and \textit{EFS} on top of baselines. We highlight $\textbf{best}$ and \underline{second best} results.}
    \begin{tabular}{ccccccc}
    \toprule
    Methods & \multicolumn{2}{c}{CIFAR10} & \multicolumn{2}{c}{CIFAR100} & \multicolumn{2}{c}{DTD} \\
     & Acc\,$\!^{\scriptstyle \uparrow}$ & Forg\,$\!^{\scriptstyle \downarrow}$ & Acc\,$\!^{\scriptstyle \uparrow}$ & Forg\,$\!^{\scriptstyle \downarrow}$ & Acc\,$\!^{\scriptstyle \uparrow}$ & Forg\,$\!^{\scriptstyle \downarrow}$ \\
    \midrule
    PiSSA & $99.48_{\pm0.03}$ & $4.36_{\pm0.25}$ & $94.96_{\pm0.05}$ & $12.63_{\pm0.78}$ & $85.51_{\pm0.52}$ & $19.46_{\pm4.99}$ \\
    LL  & $\bm{99.61}_{\pm0.03}$ & $2.39_{\pm0.52}$ & $\bm{95.43}_{\pm0.13}$ & $6.51_{\pm0.50}$ & $86.16_{\pm0.73}$ & $16.60_{\pm4.91}$ \\
    MiLoRA & $\underline{99.59}_{\pm0.03}$ & $3.81_{\pm0.55}$ & $\underline{95.30}_{\pm0.08}$ & $5.40_{\pm0.71}$ & $86.04_{\pm0.27}$ & $31.05_{\pm8.15}$ \\
    \midrule
    PiSSA (+ZS) & $99.51_{\pm0.04}$ & $4.57_{\pm1.00}$ & $94.66_{\pm0.09}$ & $3.84_{\pm0.24}$ & $85.53_{\pm0.16}$ & $28.52_{\pm2.79}$ \\
    LL (+ZS) & $99.53_{\pm0.07}$ & $\bm{0.54}_{\pm0.03}$ & $94.79_{\pm0.07}$ & $\bm{0.50}_{\pm0.05}$ & $\underline{86.24}_{\pm0.15}$ & $\bm{2.21}_{\pm0.07}$ \\
    MiLoRA (+ZS) & $99.56_{\pm0.02}$ & $1.05_{\pm0.14}$ & $94.65_{\pm0.12}$ & $\underline{1.19}_{\pm0.13}$ & $85.97_{\pm0.46}$ & $\underline{2.78}_{\pm0.26}$ \\
    PiSSA (+EFS) & $99.51_{\pm0.04}$ & $4.54_{\pm1.17}$ & $95.01_{\pm0.03}$ & $6.29_{\pm0.50}$ & $85.84_{\pm0.20}$ & $26.59_{\pm2.16}$ \\
    LL (+EFS) & $99.55_{\pm0.03}$ & $\underline{0.82}_{\pm0.18}$ & $95.28_{\pm0.08}$ & $1.95_{\pm0.22}$ & $\bm{86.49}_{\pm0.40}$ & $5.29_{\pm1.10}$ \\
    MiLoRA (+EFS) & $99.55_{\pm0.02}$ & $1.15_{\pm0.19}$ & $95.26_{\pm0.09}$ & $3.03_{\pm0.52}$ & $86.13_{\pm0.44}$ & $10.93_{\pm2.99}$ \\
    \bottomrule
    \end{tabular}
    
    \begin{tabular}{ccccccc}
    \toprule
    Methods & \multicolumn{2}{c}{Caltech101} & \multicolumn{2}{c}{Caltech256} & \multicolumn{2}{c}{Food101} \\
     & Acc\,$\!^{\scriptstyle \uparrow}$ & Forg\,$\!^{\scriptstyle \downarrow}$ & Acc\,$\!^{\scriptstyle \uparrow}$ & Forg\,$\!^{\scriptstyle \downarrow}$ & Acc\,$\!^{\scriptstyle \uparrow}$ & Forg\,$\!^{\scriptstyle \downarrow}$ \\
    \midrule
    PiSSA & $92.64_{\pm0.66}$ & $10.13_{\pm0.47}$ & $96.63_{\pm0.13}$ & $11.21_{\pm0.28}$ & $95.02_{\pm0.03}$ & $5.85_{\pm0.34}$ \\
    LL  & $93.35_{\pm0.43}$ & $7.23_{\pm1.09}$ & $\underline{97.00}_{\pm0.15}$ & $7.60_{\pm1.16}$ & $95.35_{\pm0.03}$ & $2.44_{\pm0.20}$ \\
    MiLoRA & $\underline{93.39}_{\pm0.40}$ & $12.20_{\pm2.14}$ & $\bm{97.13}_{\pm0.15}$ & $8.55_{\pm1.03}$ & $\underline{95.36}_{\pm0.06}$ & $2.73_{\pm0.15}$ \\
    \midrule
    PiSSA (+ZS) & $92.26_{\pm0.62}$ & $5.84_{\pm0.20}$ & $96.89_{\pm0.13}$ & $3.21_{\pm0.23}$ & $94.75_{\pm0.14}$ & $3.42_{\pm0.23}$ \\
    LL (+ZS) & $91.18_{\pm0.17}$ & $\bm{0.90}_{\pm0.02}$ & $96.90_{\pm0.09}$ & $\bm{1.24}_{\pm0.04}$ & $94.93_{\pm0.09}$ & $\bm{0.63}_{\pm0.09}$ \\
    MiLoRA (+ZS) & $91.63_{\pm0.59}$ & $\underline{1.88}_{\pm0.15}$ & $96.89_{\pm0.09}$ & $\underline{1.61}_{\pm0.11}$ & $94.83_{\pm0.03}$ & $\underline{1.28}_{\pm0.07}$ \\
    PiSSA (+EFS) & $92.86_{\pm0.99}$ & $11.26_{\pm0.34}$ & $96.62_{\pm0.17}$ & $9.00_{\pm0.95}$ & $94.99_{\pm0.14}$ & $5.04_{\pm0.29}$ \\
    LL (+EFS) & $92.86_{\pm0.30}$ & $5.42_{\pm0.84}$ & $96.63_{\pm0.29}$ & $5.63_{\pm0.66}$ & $\bm{95.43}_{\pm0.07}$ & $1.78_{\pm0.07}$ \\
    MiLoRA (+EFS) & $\bm{93.58}_{\pm0.67}$ & $7.64_{\pm1.34}$ & $96.67_{\pm0.37}$ & $6.54_{\pm0.94}$ & $95.33_{\pm0.05}$ & $1.95_{\pm0.10}$ \\
    \bottomrule
    \end{tabular}
    
    \begin{tabular}{ccccccc}
    \toprule
    Methods & \multicolumn{2}{c}{O. Pets} & \multicolumn{2}{c}{O. Flowers} & \multicolumn{2}{c}{S. Cars} \\
     & Acc\,$\!^{\scriptstyle \uparrow}$ & Forg\,$\!^{\scriptstyle \downarrow}$ & Acc\,$\!^{\scriptstyle \uparrow}$ & Forg\,$\!^{\scriptstyle \downarrow}$ & Acc\,$\!^{\scriptstyle \uparrow}$ & Forg\,$\!^{\scriptstyle \downarrow}$ \\
    \midrule
    PiSSA & $95.91_{\pm0.05}$ & $7.37_{\pm1.27}$ & $99.67_{\pm0.02}$ & $4.99_{\pm0.52}$ & $94.20_{\pm0.26}$ & $7.98_{\pm0.82}$ \\
    LL  & $96.41_{\pm0.18}$ & $3.69_{\pm0.31}$ & $\bm{99.71}_{\pm0.01}$ & $2.33_{\pm0.23}$ & $94.43_{\pm0.03}$ & $3.26_{\pm0.15}$ \\
    MiLoRA & $96.38_{\pm0.20}$ & $5.10_{\pm0.78}$ & $\underline{99.70}_{\pm0.02}$ & $3.20_{\pm0.30}$ & $\bm{94.55}_{\pm0.07}$ & $3.64_{\pm0.22}$ \\
    \midrule
    PiSSA (+ZS) & $96.42_{\pm0.42}$ & $6.36_{\pm0.88}$ & $\underline{99.70}_{\pm0.02}$ & $4.39_{\pm0.64}$ & $94.07_{\pm0.17}$ & $8.12_{\pm1.21}$ \\
    LL (+ZS) & $\bm{96.67}_{\pm0.06}$ & $\bm{0.72}_{\pm0.07}$ & $99.69_{\pm0.01}$ & $\bm{-0.13}_{\pm0.03}$ & $94.24_{\pm0.18}$ & $\bm{1.48}_{\pm0.09}$ \\
    MiLoRA (+ZS) & $\underline{96.48}_{\pm0.15}$ & $\underline{1.74}_{\pm0.17}$ & $\underline{99.70}_{\pm0.02}$ & $\underline{0.23}_{\pm0.05}$ & $94.11_{\pm0.19}$ & $2.27_{\pm0.13}$ \\
    PiSSA (+EFS) & $96.08_{\pm0.30}$ & $7.01_{\pm1.10}$ & $\bm{99.71}_{\pm0.02}$ & $4.40_{\pm0.48}$ & $94.14_{\pm0.30}$ & $7.23_{\pm0.27}$ \\
    LL (+EFS) & $96.41_{\pm0.08}$ & $2.41_{\pm0.32}$ & $\bm{99.71}_{\pm0.01}$ & $0.92_{\pm0.11}$ & $\underline{94.53}_{\pm0.11}$ & $\underline{2.13}_{\pm0.15}$ \\
    MiLoRA (+EFS) & $96.33_{\pm0.12}$ & $3.19_{\pm0.31}$ & $\bm{99.71}_{\pm0.01}$ & $1.29_{\pm0.07}$ & $94.50_{\pm0.15}$ & $2.41_{\pm0.23}$ \\
    \bottomrule
    \end{tabular}
    
    \begin{tabular}{ccccc|cc}
    \toprule
    Methods & \multicolumn{2}{c}{S. Dogs} & \multicolumn{2}{c}{FGVC Aircraft} & \multicolumn{2}{c}{Average} \\
     & Acc\,$\!^{\scriptstyle \uparrow}$ & Forg\,$\!^{\scriptstyle \downarrow}$ & Acc\,$\!^{\scriptstyle \uparrow}$ & Forg\,$\!^{\scriptstyle \downarrow}$ & Acc\,$\!^{\scriptstyle \uparrow}$ & Forg\,$\!^{\scriptstyle \downarrow}$ \\
    \midrule
    PiSSA & $89.55_{\pm0.28}$ & $9.99_{\pm1.62}$ & $\bm{94.78}_{\pm0.48}$ & $7.68_{\pm1.21}$ & $94.40_{\pm0.23}$ & $9.24_{\pm1.14}$ \\
    LL  & $90.22_{\pm0.22}$ & $4.75_{\pm0.63}$ & $\underline{94.73}_{\pm0.33}$ & $1.47_{\pm0.18}$ & $\bm{94.76}_{\pm0.21}$ & $5.30_{\pm0.90}$ \\
    MiLoRA & $90.17_{\pm0.16}$ & $5.85_{\pm0.72}$ & $94.22_{\pm0.37}$ & $2.09_{\pm0.35}$ & $\underline{94.71}_{\pm0.16}$ & $7.60_{\pm1.37}$ \\
    \midrule
    PiSSA (+ZS) & $90.22_{\pm0.22}$ & $5.45_{\pm0.81}$ & $93.31_{\pm0.37}$ & $9.28_{\pm1.07}$ & $94.30_{\pm0.22}^{{\color{red!75!black} -0.1\%}}$ & $7.55_{\pm0.85}^{{\color{green!80!black} -18.3\%}}$ \\
    LL (+ZS) & $\bm{90.48}_{\pm0.13}$ & $\bm{0.85}_{\pm0.05}$ & $93.19_{\pm0.15}$ & $\bm{1.03}_{\pm0.11}$ & $94.35_{\pm0.11}^{{\color{red!75!black} -0.4\%}}$ & $\bm{0.91}_{\pm0.06}^{{\color{green!80!black} -82.8\%}}$ \\
    MiLoRA (+ZS) & $\underline{90.40}_{\pm0.08}$ & $\underline{1.97}_{\pm0.12}$ & $92.90_{\pm0.17}$ & $2.61_{\pm0.18}$ & $94.28_{\pm0.17}^{{\color{red!75!black} -0.5\%}}$ & $\underline{1.69}_{\pm0.14}^{{\color{green!80!black} -77.8\%}}$ \\
    PiSSA (+EFS) & $89.70_{\pm0.27}$ & $8.66_{\pm1.75}$ & $94.58_{\pm0.47}$ & $7.85_{\pm2.43}$ & $94.46_{\pm0.27}^{{\color{green!80!black} +0.1\%}}$ & $8.90_{\pm1.04}^{{\color{green!80!black} -3.7\%}}$ \\
    LL (+EFS) & $90.30_{\pm0.15}$ & $3.71_{\pm0.33}$ & $94.65_{\pm0.38}$ & $\underline{1.05}_{\pm0.10}$ & $\underline{94.71}_{\pm0.17}^{{\color{red!75!black} -0.1\%}}$ & $2.83_{\pm0.37}^{{\color{green!80!black} -46.6\%}}$ \\
    MiLoRA (+EFS) & $90.19_{\pm0.23}$ & $4.29_{\pm0.55}$ & $94.35_{\pm0.36}$ & $1.50_{\pm0.16}$ & $94.69_{\pm0.23}^{{\color{green!80!black} +0.0\%}}$ & $3.99_{\pm0.67}^{{\color{green!80!black} -47.5\%}}$ \\
    \bottomrule
    \end{tabular}
    \label{tab:dinov2_cls_detail}
\end{table*}

\clearpage
\newpage
\section{Monocular Depth Estimation}
In Table~\ref{tab:mde_details} we report the detailed monocular depth estimation results from Table~\ref{tab:mde} in the main paper, including baseline methods. As shown in the table, our proposed LSLoRA achieves better performance-forgetting trade-offs.

\begin{table*}[h]
    \setlength{\tabcolsep}{2pt} 
    \centering
    \fontsize{6}{7}\selectfont
    \caption{Results when fine-tuning a pre-trained DepthAnything model from indoor (NYU) to outdoor (KITTI) scenes, and vice versa. We report Root Mean Square Error (RMSE) and respective forgetting (RMSE Forg), and Absolute Relative Error (AbsRel) and respective forgetting (AbsRel Forg). Superscripts show average percentage \textcolor{green!80!black}{gains} and \textcolor{red!75!black}{losses} of our LSLoRA strategies \textit{ZS} and \textit{EFS} on top of baselines. We highlight $\textbf{best}$ and \underline{second best} results.}
    \begin{tabular}{l cccc cccc}
    \toprule
    & \multicolumn{4}{c}{NYU $\rightarrow$ KITTI} & \multicolumn{4}{c}{KITTI $\rightarrow$ NYU} \\
    \cmidrule(lr){2-5} \cmidrule(lr){6-9}
    Start & RMSE\,$\!^{\scriptstyle \downarrow}$ & RMSE Forg\,$\!^{\scriptstyle \downarrow}$ & AbsRel\,$\!^{\scriptstyle \downarrow}$ & AbsRel Forg\,$\!^{\scriptstyle \downarrow}$ & RMSE\,$\!^{\scriptstyle \downarrow}$ & RMSE Forg\,$\!^{\scriptstyle \downarrow}$ & AbsRel\,$\!^{\scriptstyle \downarrow}$ & AbsRel Forg\,$\!^{\scriptstyle \downarrow}$ \\
    \midrule
    Full & $\bm{2.0177}_{\pm0.0109}$ & $0.7403_{\pm0.0143}$ & $\bm{0.0488}_{\pm0.0002}$ & $0.2963_{\pm0.0049}$
         & $\bm{0.2205}_{\pm0.0008}$ & $0.7210_{\pm0.2880}$ & $\bm{0.0602}_{\pm0.0003}$ & $0.0933_{\pm0.0377}$ \\
    LoRA & $2.1440_{\pm0.0038}$ & $0.0720_{\pm0.0036}$ & $0.0527_{\pm0.0001}$ & $0.0309_{\pm0.0019}$
         & $0.2370_{\pm0.0004}$ & $0.5685_{\pm0.0145}$ & $0.0627_{\pm0.0002}$ & $0.0780_{\pm0.0020}$ \\
    DoRA & $2.1456_{\pm0.0004}$ & $0.0735_{\pm0.0021}$ & $0.0527_{\pm0.0001}$ & $0.0315_{\pm0.0009}$
         & $0.2370_{\pm0.0005}$ & $0.5701_{\pm0.0140}$ & $0.0627_{\pm0.0001}$ & $0.0782_{\pm0.0019}$ \\
    OPLoRA & $3.0723_{\pm0.0226}$ & $0.0089_{\pm0.0453}$ & $0.0781_{\pm0.0009}$ & $0.0351_{\pm0.0185}$
           & $0.4229_{\pm0.0056}$ & $\bm{-0.4654}_{\pm0.4658}$ & $0.1224_{\pm0.0025}$ & $\bm{-0.0407}_{\pm0.0593}$ \\
    AdaLoRA & $2.3494_{\pm0.0069}$ & $\bm{-0.0000}_{\pm0.0000}$ & $0.0595_{\pm0.0001}$ & $\bm{-0.0000}_{\pm0.0000}$
            & $0.2703_{\pm0.0006}$ & $\underline{-0.0006}_{\pm0.0000}$ & $0.0741_{\pm0.0004}$ & $-0.0000_{\pm0.0000}$ \\
    KeepLoRA & $2.2176_{\pm0.0181}$ & $0.5371_{\pm0.3262}$ & $0.0568_{\pm0.0017}$ & $0.2452_{\pm0.1364}$ & $0.2562_{\pm0.0044}$ & $0.9870_{\pm0.8286}$ & $0.0686_{\pm0.0016}$ & $0.1251_{\pm0.0988}$ \\
    \midrule
    PiSSA
     & $\underline{2.0805}_{\pm0.0041}$ & $0.1980_{\pm0.0070}$ & $\underline{0.0504}_{\pm0.0001}$ & $0.0907_{\pm0.0022}$
     & $\underline{0.2286}_{\pm0.0004}$ & $0.5040_{\pm0.0253}$ & $\underline{0.0605}_{\pm0.0001}$ & $0.0681_{\pm0.0033}$ \\
    LL
     & $2.1580_{\pm0.0025}$ & $0.0413_{\pm0.0014}$ & $0.0529_{\pm0.0001}$ & $0.0180_{\pm0.0007}$
     & $0.2370_{\pm0.0002}$ & $0.3598_{\pm0.0083}$ & $0.0632_{\pm0.0003}$ & $0.0500_{\pm0.0011}$ \\
    MiLoRA
     & $2.1613_{\pm0.0003}$ & $0.0434_{\pm0.0006}$ & $0.0532_{\pm0.0000}$ & $0.0147_{\pm0.0003}$
     & $0.2375_{\pm0.0001}$ & $0.5023_{\pm0.0088}$ & $0.0631_{\pm0.0002}$ & $0.0688_{\pm0.0012}$ \\
    \midrule
    PiSSA + ZS
     & $2.2052_{\pm0.0073}^{{\color{red!75!black} +6.0\%}}$ & $0.0442_{\pm0.0029}^{{\color{green!80!black} -77.7\%}}$ & $0.0544_{\pm0.0001}^{{\color{red!75!black} +7.9\%}}$ & $0.0188_{\pm0.0015}^{{\color{green!80!black} -79.3\%}}$
     & $0.2439_{\pm0.0002}^{{\color{red!75!black} +6.7\%}}$ & $0.5857_{\pm0.0231}^{{\color{red!75!black} +16.2\%}}$ & $0.0650_{\pm0.0002}^{{\color{red!75!black} +7.4\%}}$ & $0.0806_{\pm0.0031}^{{\color{red!75!black} +18.4\%}}$ \\
    LL + ZS
     & $2.3025_{\pm0.0039}^{{\color{red!75!black} +6.7\%}}$ & $\underline{0.0013}_{\pm0.0000}^{{\color{green!80!black} -96.9\%}}$ & $0.0578_{\pm0.0001}^{{\color{red!75!black} +9.3\%}}$ & $\underline{0.0004}_{\pm0.0000}^{{\color{green!80!black} -97.8\%}}$
     & $0.2590_{\pm0.0005}^{{\color{red!75!black} +9.3\%}}$ & $\underline{0.0504}_{\pm0.0009}^{{\color{green!80!black} -86.0\%}}$ & $0.0705_{\pm0.0003}^{{\color{red!75!black} +11.6\%}}$ & $\underline{0.0077}_{\pm0.0001}^{{\color{green!80!black} -84.6\%}}$ \\
    MiLoRA + ZS
     & $2.3007_{\pm0.0071}^{{\color{red!75!black} +6.4\%}}$ & $0.0031_{\pm0.0001}^{{\color{green!80!black} -92.9\%}}$ & $0.0577_{\pm0.0001}^{{\color{red!75!black} +8.5\%}}$ & $0.0008_{\pm0.0000}^{{\color{green!80!black} -94.6\%}}$
     & $0.2575_{\pm0.0004}^{{\color{red!75!black} +8.4\%}}$ & $0.2100_{\pm0.0022}^{{\color{green!80!black} -58.2\%}}$ & $0.0697_{\pm0.0003}^{{\color{red!75!black} +10.5\%}}$ & $0.0304_{\pm0.0003}^{{\color{green!80!black} -55.8\%}}$ \\
    PiSSA + EFS
     & $2.1119_{\pm0.0063}^{{\color{red!75!black} +1.5\%}}$ & $0.1319_{\pm0.0047}^{{\color{green!80!black} -33.4\%}}$ & $0.0512_{\pm0.0002}^{{\color{red!75!black} +1.6\%}}$ & $0.0597_{\pm0.0021}^{{\color{green!80!black} -34.2\%}}$
     & $0.2315_{\pm0.0004}^{{\color{red!75!black} +1.3\%}}$ & $0.5776_{\pm0.0323}^{{\color{red!75!black} +14.6\%}}$ & $0.0612_{\pm0.0001}^{{\color{red!75!black} +1.2\%}}$ & $0.0782_{\pm0.0043}^{{\color{red!75!black} +14.8\%}}$ \\
    LL + EFS
     & $2.1831_{\pm0.0044}^{{\color{red!75!black} +1.2\%}}$ & $0.0207_{\pm0.0005}^{{\color{green!80!black} -49.9\%}}$ & $0.0538_{\pm0.0001}^{{\color{red!75!black} +1.7\%}}$ & $0.0080_{\pm0.0001}^{{\color{green!80!black} -55.6\%}}$
     & $0.2400_{\pm0.0003}^{{\color{red!75!black} +1.3\%}}$ & $0.3104_{\pm0.0062}^{{\color{green!80!black} -13.7\%}}$ & $0.0642_{\pm0.0003}^{{\color{red!75!black} +1.6\%}}$ & $0.0433_{\pm0.0009}^{{\color{green!80!black} -13.4\%}}$ \\
    MiLoRA + EFS
     & $2.1848_{\pm0.0024}^{{\color{red!75!black} +1.1\%}}$ & $0.0250_{\pm0.0009}^{{\color{green!80!black} -42.4\%}}$ & $0.0539_{\pm0.0001}^{{\color{red!75!black} +1.3\%}}$ & $0.0077_{\pm0.0003}^{{\color{green!80!black} -47.6\%}}$
     & $0.2405_{\pm0.0002}^{{\color{red!75!black} +1.3\%}}$ & $0.4319_{\pm0.0068}^{{\color{green!80!black} -14.0\%}}$ & $0.0642_{\pm0.0002}^{{\color{red!75!black} +1.7\%}}$ & $0.0596_{\pm0.0010}^{{\color{green!80!black} -13.4\%}}$ \\
    \bottomrule
    \end{tabular}
    \label{tab:mde_details}
\end{table*}

\section{Semantic Segmentation}
In Table~\ref{tab:semseg_details} we report the detailed semantic segmentation results from Table~\ref{tab:semseg} in the main paper, including baseline methods. As shown in the table, our proposed LSLoRA achieves better performance-forgetting trade-offs.

\begin{table*}[h]
    \setlength{\tabcolsep}{3pt}
    \centering
    \scriptsize
    \caption{Results when fine-tuning an ImageNet-1K pre-trained ViT-B model for semantic segmentation on ADE20K \citep{zhou2017scene} and Cityscapes \citep{cordts2016cityscapes}. We report overall Accuracy (aAcc), mean Intersection over Union (mIoU), mean Accuracy (mAcc), and Forgetting. Superscripts show average percentage \textcolor{green!80!black}{gains} and \textcolor{red!75!black}{losses} of our LSLoRA strategies \textit{ZS} and \textit{EFS} on top of baselines.We highlight $\textbf{best}$ and \underline{second best} results.}
    \begin{tabular}{l cccc cccc}
    \toprule
    & \multicolumn{4}{c}{ADE20K} & \multicolumn{4}{c}{Cityscapes} \\
    \cmidrule(lr){2-5} \cmidrule(lr){6-9}
    Method & aAcc\,$\!^{\scriptstyle \uparrow}$ & mIoU\,$\!^{\scriptstyle \uparrow}$ & mAcc\,$\!^{\scriptstyle \uparrow}$ & Forg\,$\!^{\scriptstyle \downarrow}$ & aAcc\,$\!^{\scriptstyle \uparrow}$ & mIoU\,$\!^{\scriptstyle \uparrow}$ & mAcc\,$\!^{\scriptstyle \uparrow}$ & Forg\,$\!^{\scriptstyle \downarrow}$ \\
    \midrule
    Full & $\bm{80.32}_{\pm0.14}$ & $\bm{42.16}_{\pm0.46}$ & $\bm{55.30}_{\pm0.54}$ & $26.27_{\pm1.87}$ & $\bm{95.19}_{\pm0.19}$ & $\bm{75.46}_{\pm0.36}$ & $\bm{84.66}_{\pm0.05}$ & $25.82_{\pm2.22}$ \\
    LoRA & $78.55_{\pm0.13}$ & $38.85_{\pm0.41}$ & $53.00_{\pm0.84}$ & $12.43_{\pm0.22}$ & $94.23_{\pm0.31}$ & $69.91_{\pm0.41}$ & $80.22_{\pm0.13}$ & $8.32_{\pm0.40}$ \\
    DoRA & $78.60_{\pm0.14}$ & $38.69_{\pm0.46}$ & $52.91_{\pm0.88}$ & $12.57_{\pm0.68}$ & $94.22_{\pm0.38}$ & $69.98_{\pm0.59}$ & $80.27_{\pm0.29}$ & $8.52_{\pm0.51}$ \\
    OPLoRA & $78.43_{\pm0.26}$ & $38.29_{\pm0.54}$ & $52.59_{\pm0.69}$ & $4.83_{\pm0.34}$ & $94.29_{\pm0.39}$ & $68.91_{\pm0.75}$ & $79.24_{\pm0.31}$ & $2.88_{\pm0.33}$ \\
    AdaLoRA & $77.89_{\pm0.20}$ & $37.43_{\pm0.36}$ & $52.03_{\pm0.65}$ & $7.03_{\pm0.13}$ & $93.98_{\pm0.12}$ & $66.96_{\pm0.51}$ & $77.54_{\pm0.69}$ & $5.00_{\pm0.08}$ \\
    KeepLoRA & $78.61_{\pm 0.19}$ & $38.90_{\pm 0.44}$ & $53.46_{\pm 0.86}$ & $12.43_{\pm 0.26}$ & $94.44_{\pm 0.42}$ & $70.05_{\pm 0.32}$ & $80.02_{\pm 0.23}$ & $8.47_{\pm 0.23}$ \\
    \midrule
    PiSSA & $76.97_{\pm0.18}$ & $34.78_{\pm0.46}$ & $48.81_{\pm0.74}$ & $17.20_{\pm0.36}$ & $94.24_{\pm0.07}$ & $69.06_{\pm0.45}$ & $79.12_{\pm0.33}$ & $11.03_{\pm0.64}$ \\
    LL & $78.58_{\pm0.17}$ & $38.78_{\pm0.28}$ & $53.18_{\pm0.74}$ & $8.60_{\pm0.23}$ & $94.38_{\pm0.20}$ & $70.16_{\pm0.22}$ & $80.46_{\pm0.17}$ & $5.70_{\pm0.12}$ \\
    MiLoRA & $\underline{78.66}_{\pm0.17}$ & $\underline{39.07}_{\pm0.37}$ & $\underline{53.48}_{\pm0.80}$ & $9.97_{\pm0.10}$ & $\underline{94.46}_{\pm0.24}$ & $\underline{70.19}_{\pm0.43}$ & $\underline{80.48}_{\pm0.10}$ & $7.03_{\pm0.13}$ \\
    \midrule
    PiSSA + ZS & $73.36_{\pm0.34}^{\textcolor{red!75!black}{-4.7\%}}$ & $27.19_{\pm0.41}^{\textcolor{red!75!black}{-21.8\%}}$ & $39.61_{\pm0.80}^{\textcolor{red!75!black}{-18.8\%}}$ & $15.65_{\pm0.44}^{\textcolor{green!80!black}{-9.0\%}}$ & $92.79_{\pm0.18}^{\textcolor{red!75!black}{-1.5\%}}$ & $61.21_{\pm0.21}^{\textcolor{red!75!black}{-11.4\%}}$ & $72.93_{\pm0.18}^{\textcolor{red!75!black}{-7.8\%}}$ & $7.42_{\pm0.22}^{\textcolor{green!80!black}{-32.7\%}}$ \\
    LL + ZS & $75.57_{\pm0.46}^{\textcolor{red!75!black}{-3.8\%}}$ & $32.94_{\pm0.47}^{\textcolor{red!75!black}{-15.1\%}}$ & $47.44_{\pm0.71}^{\textcolor{red!75!black}{-10.8\%}}$ & $\bm{0.43}_{\pm0.05}^{\textcolor{green!80!black}{-95.0\%}}$ & $92.26_{\pm0.46}^{\textcolor{red!75!black}{-2.2\%}}$ & $62.52_{\pm0.50}^{\textcolor{red!75!black}{-10.9\%}}$ & $74.61_{\pm0.65}^{\textcolor{red!75!black}{-7.3\%}}$ & $\bm{-0.00}_{\pm0.00}^{\textcolor{green!80!black}{-100.0\%}}$ \\
    MiLoRA + ZS & $75.92_{\pm0.36}^{\textcolor{red!75!black}{-3.5\%}}$ & $33.88_{\pm0.15}^{\textcolor{red!75!black}{-13.3\%}}$ & $48.45_{\pm0.76}^{\textcolor{red!75!black}{-9.4\%}}$ & $2.23_{\pm0.13}^{\textcolor{green!80!black}{-77.6\%}}$ & $91.84_{\pm0.79}^{\textcolor{red!75!black}{-2.8\%}}$ & $61.52_{\pm0.32}^{\textcolor{red!75!black}{-12.4\%}}$ & $74.32_{\pm0.23}^{\textcolor{red!75!black}{-7.7\%}}$ & $0.88_{\pm0.05}^{\textcolor{green!80!black}{-87.5\%}}$ \\
    PiSSA + EFS & $76.22_{\pm0.26}^{\textcolor{red!75!black}{-1.0\%}}$ & $33.21_{\pm0.39}^{\textcolor{red!75!black}{-4.5\%}}$ & $47.12_{\pm0.15}^{\textcolor{red!75!black}{-3.5\%}}$ & $13.38_{\pm0.22}^{\textcolor{green!80!black}{-22.2\%}}$ & $93.99_{\pm0.10}^{\textcolor{red!75!black}{-0.3\%}}$ & $67.73_{\pm0.12}^{\textcolor{red!75!black}{-1.9\%}}$ & $78.16_{\pm0.20}^{\textcolor{red!75!black}{-1.2\%}}$ & $7.08_{\pm0.22}^{\textcolor{green!80!black}{-35.8\%}}$ \\
    LL + EFS & $78.04_{\pm0.20}^{\textcolor{red!75!black}{-0.7\%}}$ & $37.66_{\pm0.08}^{\textcolor{red!75!black}{-2.9\%}}$ & $52.12_{\pm0.64}^{\textcolor{red!75!black}{-2.0\%}}$ & $\underline{1.68}_{\pm0.05}^{\textcolor{green!80!black}{-80.5\%}}$ & $94.08_{\pm0.23}^{\textcolor{red!75!black}{-0.3\%}}$ & $68.12_{\pm0.46}^{\textcolor{red!75!black}{-2.9\%}}$ & $79.03_{\pm0.25}^{\textcolor{red!75!black}{-1.8\%}}$ & $\underline{0.85}_{\pm0.10}^{\textcolor{green!80!black}{-85.1\%}}$ \\
    MiLoRA + EFS & $78.06_{\pm0.12}^{\textcolor{red!75!black}{-0.8\%}}$ & $37.82_{\pm0.23}^{\textcolor{red!75!black}{-3.2\%}}$ & $52.12_{\pm0.61}^{\textcolor{red!75!black}{-2.5\%}}$ & $2.40_{\pm0.12}^{\textcolor{green!80!black}{-75.9\%}}$ & $93.59_{\pm0.49}^{\textcolor{red!75!black}{-0.9\%}}$ & $67.27_{\pm0.83}^{\textcolor{red!75!black}{-4.2\%}}$ & $78.61_{\pm0.37}^{\textcolor{red!75!black}{-2.3\%}}$ & $1.20_{\pm0.00}^{\textcolor{green!80!black}{-82.9\%}}$ \\
    \bottomrule
    \end{tabular}
    \label{tab:semseg_details}
\end{table*}

\clearpage
\newpage

\section{Video Segmentation}
\label{app:video_semseg}

In Table~\ref{tab:vip_dinov3_vitb16_bapissa_details} we report the detailed video segmentation results from Table~\ref{tab:vip_dinov3_vitb16_bapissa} in the main paper, including baseline methods. As shown in the table, our proposed LSLoRA achieves competitive performance-forgetting trade-offs.

\begin{table}[h]
\setlength{\tabcolsep}{6pt}
\scriptsize
\centering
\caption{Results when fine-tuning a pre-trained DINOv3 ViT-B/16 model for video segmentation on DAVIS and VIP datasets with rank 128. We report the mean $\pm$ std of 3 independent runs. Superscripts show average percentage \textcolor{green!80!black}{gains} and \textcolor{red!75!black}{losses} of our LSLoRA strategies \textit{ZS} and \textit{EFS} on top of baselines. We highlight $\textbf{best}$ and \underline{second best} results.}
\label{tab:vip_dinov3_vitb16_bapissa_details}
    \begin{tabular}{@{}l cc cc@{}}
    \toprule
     & \multicolumn{2}{c}{DAVIS}
     & \multicolumn{2}{c}{VIP} \\
    \cmidrule(lr){2-3}
    \cmidrule(lr){4-5}
    Method
     & \multicolumn{1}{c}{J\&F$\uparrow$} & \multicolumn{1}{c}{Forg$\downarrow$}
     & \multicolumn{1}{c}{mIoU$\uparrow$} & \multicolumn{1}{c}{Forg$\downarrow$} \\
    \midrule
    Full
     & $\mathbf{74.03}_{\pm0.05}$ & $0.493_{\pm0.031}$
     & $\bm{52.58}_{\pm0.22}$ & $2.277_{\pm0.046}$ \\
    LoRA
     & $73.43_{\pm0.05}$ & $0.047_{\pm0.017}$
     & $51.87_{\pm0.08}$ & $1.607_{\pm0.024}$ \\
    DoRA
     & $73.43_{\pm0.05}$ & $0.050_{\pm0.016}$
     & $51.86_{\pm0.05}$ & $1.613_{\pm0.026}$ \\
    OPLoRA
     & $73.33_{\pm0.05}$ & $0.013_{\pm0.005}$
     & $51.94_{\pm0.03}$ & $1.140_{\pm0.037}$ \\
    AdaLoRA
     & $72.40_{\pm0.00}$ & $\mathbf{0.000}_{\pm0.000}$
     & $44.57_{\pm0.00}$ & $\mathbf{-0.003}_{\pm0.005}$ \\
    KeepLoRA
     & $73.73_{\pm0.12}$ & $0.063_{\pm0.019}$
     & $52.21_{\pm0.09}$ & $1.043_{\pm0.124}$ \\
    \midrule
    PiSSA
     & $73.87_{\pm0.06}$ & $0.522_{\pm0.058}$
     & $\underline{52.79}_{\pm0.15}$ & $3.453_{\pm0.047}$ \\
    LL
     & $\underline{73.97}_{\pm0.12}$ & $0.065_{\pm0.002}$
     & $52.36_{\pm0.06}$ & $1.076_{\pm0.012}$ \\
    MiLoRA
     & $73.93_{\pm0.12}$ & $0.109_{\pm0.003}$
     & $51.44_{\pm0.31}$ & $1.351_{\pm0.017}$ \\
    \midrule
    PiSSA + ZS
     & $73.63_{\pm0.21}^{\textcolor{red!75!black}{-0.3\%}}$ & $0.395_{\pm0.046}^{\textcolor{green!80!black}{-24.3\%}}$
     & $51.09_{\pm0.24}^{\textcolor{red!75!black}{-3.2\%}}$ & $3.031_{\pm0.027}^{\textcolor{green!80!black}{-12.2\%}}$ \\
    LL + ZS
     & $73.20_{\pm0.10}^{\textcolor{red!75!black}{-1.0\%}}$ & $0.023_{\pm0.008}^{\textcolor{green!80!black}{-64.6\%}}$
     & $50.54_{\pm0.05}^{\textcolor{red!75!black}{-3.5\%}}$ & $\underline{0.488}_{\pm0.019}^{\textcolor{green!80!black}{-54.6\%}}$ \\
    MiLoRA + ZS
     & $73.33_{\pm0.12}^{\textcolor{red!75!black}{-0.8\%}}$ & $\underline{0.002}_{\pm0.007}^{\textcolor{green!80!black}{-98.2\%}}$
     & $49.89_{\pm0.02}^{\textcolor{red!75!black}{-3.0\%}}$ & $0.702_{\pm0.014}^{\textcolor{green!80!black}{-48.0\%}}$ \\
    PiSSA + EFS
     & $73.90_{\pm0.10}^{\textcolor{green!80!black}{+0.0\%}}$ & $0.402_{\pm0.056}^{\textcolor{green!80!black}{-23.0\%}}$
     & $52.03_{\pm0.35}^{\textcolor{red!75!black}{-1.4\%}}$ & $2.570_{\pm0.012}^{\textcolor{green!80!black}{-25.6\%}}$ \\
    LL + EFS
     & $73.37_{\pm0.06}^{\textcolor{red!75!black}{-0.8\%}}$ & $0.042_{\pm0.013}^{\textcolor{green!80!black}{-35.4\%}}$
     & $51.48_{\pm0.10}^{\textcolor{red!75!black}{-1.7\%}}$ & $0.581_{\pm0.006}^{\textcolor{green!80!black}{-46.0\%}}$ \\
    MiLoRA + EFS
     & $73.53_{\pm0.06}^{\textcolor{red!75!black}{-0.5\%}}$ & $0.048_{\pm0.017}^{\textcolor{green!80!black}{-56.0\%}}$
     & $50.85_{\pm0.04}^{\textcolor{red!75!black}{-1.1\%}}$ & $0.749_{\pm0.013}^{\textcolor{green!80!black}{-43.2\%}}$ \\
    \bottomrule
    \end{tabular}
\end{table}

\end{document}